\PassOptionsToPackage{dvipsnames}{xcolor}
\documentclass[]{phai}

\usepackage{amsmath}
\usepackage{amssymb}
\usepackage{url}
\usepackage{xspace}
\newcommand{\method}{IPE\xspace}

\usepackage{colortbl}
\usepackage{multirow}
\definecolor{tabhead}{RGB}{232,242,224}

\newcommand{\numSimPairRhoAcc}{0.720}
\newcommand{\numSimPairMuAcc}{1.000}
\newcommand{\numSimPairEAcc}{0.897}
\newcommand{\numSimAstraPairRho}{0.518}
\newcommand{\numSimAstraPairMu}{0.929}
\newcommand{\numSimAstraPairE}{0.651}
\newcommand{\numPOneClips}{362}

\newcommand{\numPOneIPE}{0.808}
\newcommand{\numPOneAstra}{0.526}
\newcommand{\numIDPPIPE}{0.913}
\newcommand{\numIDPPAstra}{0.780}
\newcommand{\numIPERhoIPE}{0.884}
\newcommand{\numIPERhoAstra}{0.403}
\newcommand{\numIPEMuIPE}{0.599}
\newcommand{\numIPEMuAstra}{0.450}
\newcommand{\numIPEMuAldeIPE}{0.154}
\newcommand{\numIPEMuAldeAstra}{0.131}
\newcommand{\numIPEEIPE}{0.645}
\newcommand{\numIPEEAstra}{0.533}
\newcommand{\numIPEEAldeIPE}{0.307}

\newcommand{\numAbPriorDLLo}{0.776}
\newcommand{\numAbPriorDLHi}{0.817}
\newcommand{\numAbPriorIDPP}{0.583}
\newcommand{\numAbLikDLLo}{0.155}
\newcommand{\numAbLikDLHi}{0.356}
\newcommand{\numAbColsTotal}{eleven}
\newcommand{\numAbColsBoth}{two}
\newcommand{\numAbMeanCols}{eight}
\newcommand{\numAbMeanFus}{0.799}
\newcommand{\numAbMeanPrior}{0.642}
\newcommand{\numAbMeanLik}{0.597}

\newcommand{\numIdFusRho}{0.871}
\newcommand{\numIdLikRho}{0.900}
\newcommand{\numIdFusE}{0.763}
\newcommand{\numIdLikE}{0.778}
\newcommand{\numIdFusMu}{0.785}
\newcommand{\numIdLikMu}{0.890}

\newcommand{\numRadarPairs}{14}

\newcommand{\txtFigOneClaim}{\method{} scores highest on all \numRadarPairs{} dataset and property pairs.}
\newcommand{\txtRealStiff}{On IPE-Real squeeze, \method{} reaches a Pearson $r$ of \numIPEEIPE{}, outperforming GPT-6 Astra at \numIPEEAstra{} while achieving the lowest ALDE at \numIPEEAldeIPE{}.}
\newcommand{\txtAbStiff}{Bayesian fusion stays at or above the weaker branch on all \numAbColsTotal{} columns.}
\newcommand{\txtIdPriorFail}{In these cases the appearance prior mispredicts on unseen domains without increasing its variance, so the issue lies in the variance of the appearance prior rather than the per-cell product rule itself.}

\setcitestyle{numbers,square,comma}
\makeatletter
\def\NAT@sort{\@ne}
\def\NAT@cmprs{\@ne}
\makeatother

\crefname{section}{Sec.}{Secs.}
\Crefname{section}{Section}{Sections}
\crefname{appendix}{Sec.}{Secs.}
\Crefname{appendix}{Section}{Sections}
\crefname{subsection}{Sec.}{Secs.}
\Crefname{subsection}{Section}{Sections}
\crefname{subappendix}{Sec.}{Secs.}
\Crefname{subappendix}{Section}{Sections}
\crefname{figure}{Fig.}{Figs.}
\Crefname{figure}{Figure}{Figures}
\crefname{table}{Tab.}{Tabs.}
\Crefname{table}{Table}{Tables}
\crefname{equation}{Eq.}{Eqs.}
\Crefname{equation}{Equation}{Equations}

\makeatletter
\DeclareRobustCommand\onedot{\futurelet\@let@token\@onedot}
\def\@onedot{\ifx\@let@token.\else.\null\fi\xspace}

\def\etal{\emph{et al}\onedot}
\makeatother

\newcommand{\ci}[1]{{\scriptsize\color{gray}[#1]}}

\hypersetup{
  pdftitle={IPE: Inverse Physics Engine for Video},
  pdfauthor={Nuo Chen, Bangya Liu, Jian Zhang, Guandao Yang, Wuyang Chen, Atlas Wang, Leonidas Guibas, Gordon Wetzstein, Zhiwen Fan},
  pdfsubject={},
  pdfkeywords={}
}

\title{IPE: Inverse Physics Engine for Video}

\author[1]{Nuo Chen}
\author[2]{Bangya Liu}
\author[1]{Jian Zhang}
\author[3]{Guandao Yang}
\author[4]{Wuyang Chen}
\author[3]{Atlas Wang}
\author[5]{Leonidas Guibas}
\author[5]{Gordon Wetzstein}
\author[1]{Zhiwen Fan}

\affiliation[1]{Texas A\&M University}
\affiliation[2]{2077AI}
\affiliation[3]{University of Texas at Austin}
\affiliation[4]{Simon Fraser University}
\affiliation[5]{Stanford University}

\abstract{
We present \textbf{IPE} (\textbf{I}nverse \textbf{P}hysics \textbf{E}ngine), a feed-forward network that recovers pixel-aligned dense maps of motion-governing physical properties directly from real videos without fitting a simulator to each scene. While static visual cues merely bound an attribute within a plausible interval, pinpointing its exact value requires analyzing how that attribute shapes object dynamics across frames. Accordingly, IPE formulates estimation via Bayesian fusion in a shared latent space, computing the per-cell product of an appearance prior and a kinematic likelihood to yield a dense posterior. To ensure the kinematic likelihood extracts physical properties exclusively from motion, we introduce counterfactual mid-training, which adapts a pretrained video generator on counterfactual groups of simulated clips sharing an identical initial frame while varying a single attribute. Because both the appearance prior and the kinematic likelihood predict their own variance, the resulting posterior naturally weights each cue by its precision and handles scenes both with and without physical interaction. IPE outperforms the strongest closed-source baseline GPT-6 Astra across most real-world video benchmarks.
}

\date{\today}
\metadata[Code]{\url{https://github.com/phai-lab/IPE}}
\metadata[Project Page]{\url{https://inverse-physics-engine.github.io}}

\begin{document}

\maketitle

\begin{center}
\vspace{-1.2em}
\includegraphics[width=\textwidth]{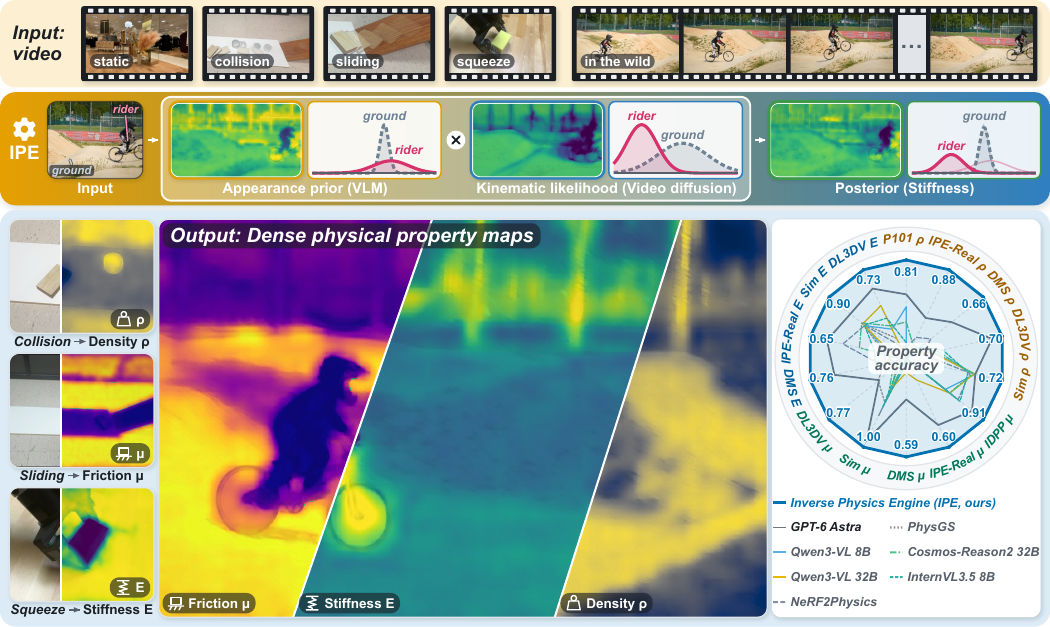}
\vspace{-2em}
\captionsetup{hypcap=false}
\captionof{figure}{\textbf{Physical properties from appearance and motion.} From videos with or without physical interaction (top), IPE multiplies the appearance prior and kinematic likelihood to estimate stiffness, where informative rider motion shifts the broad prior toward a softer posterior while uninformative ground motion preserves the appearance estimate (middle). It recovers each property from its interaction on IPE-Real (bottom left) and dense maps of all three on DAVIS (bottom center). \txtFigOneClaim}
\label{fig:teaser}
\end{center}
\vspace{0.4em}

\section{Introduction}
\label{sec:intro}
\looseness=-1 Physical properties govern how objects move, and recovering them from vision is an ill-posed problem. Humans reduce this ambiguity by drawing on prior knowledge about materials to estimate these properties from appearance~\cite{fleming2014materials,flanagan2000sizeweight} and refining their estimates from observed motion~\cite{sanborn2013reconciling,battaglia2013simulation,hamrick2016mass,schmidt2017stiffness}. Computer vision research has long sought to give machines this ability by recovering physical properties from video, a problem known as inverse physics~\cite{bhat2002computing}.

Existing methods read physical properties from either the motion or the appearance of objects. Early methods such as Galileo~\cite{wu2015galileo} estimate mass and friction by comparing the motion predicted from these properties with the motion observed in video. Later methods fit differentiable simulators to observed or generated videos~\cite{pacnerf,physdreamer,monophysics,springgaus,gic,phystwin}, and both kinds of fitting require a separate optimization for each scene. Learning-based methods such as Physics 101~\cite{wu2016physics} avoid this optimization by training networks on video to predict physical properties~\cite{wu2017learning,ye2018interpretable,idpp}, yet they output one value per object or clip in constrained settings. Another line of work avoids such constrained settings by predicting physical properties directly from appearance, with models ranging from dense property predictors~\cite{nerf2physics,vomp,pixie,physvggt,physgs} to vision-language models~\cite{qwen3vl,internvl35,cosmosreason1}. These models work well when material determines a property, but they read appearance alone, so they cannot separate objects that look identical and differ in density. 

\looseness=-1 In this work, we tackle inverse physics with a single feed-forward model that reads both the motion and the appearance of objects.
To this end, we propose \textbf{IPE} (Inverse Physics Engine), which estimates physical properties as pixel-aligned dense maps directly from real-world video.
As Fig.~\ref{fig:teaser} illustrates, IPE builds upon our insight that single-frame appearance can only bound physical properties within a plausible range, while reasoning about how they shape cross-frame motion narrows this range to a specific value.
It therefore treats appearance as a prior and kinematics as a likelihood~\cite{kersten2004bayesian}, multiplying the two in a shared latent space to form a dense posterior.

\looseness=-1 
Specifically, IPE predicts from each frame an appearance prior whose variance reflects the plausible range of each property.
It estimates the kinematic likelihood from motion across the clip, yet motion reveals a property only when objects physically interact (e.g., collide).
Beyond the model design, counterfactual mid-training addresses the lack of videos that vary a single property and forces the likelihood to learn from motion.
To do so, IPE adapts a pretrained video generator on groups of simulated clips that share their first frame and differ in one property, so appearance carries no information within a group and enters the posterior only through the prior.
This training also teaches the likelihood to predict high variance where no object moves, so the posterior follows motion where objects interact and stays close to the prior elsewhere.
IPE thus recovers dense property maps on scenes with or without physical interaction.
To further test IPE on real videos, we collect IPE-Real with 25 physically measured property levels and over 9,000 pairs of identical-looking clips that only motion can tell apart.
In summary, our contributions are as follows:
\begin{itemize}
    \item We introduce IPE, a feed-forward framework that takes a video and forms a Bayesian posterior from an appearance prior and a kinematic likelihood, recovering pixel-aligned dense maps of physical properties.
    \item We propose counterfactual mid-training, which holds the first frame fixed and varies a single property within each group of simulated clips, forcing the kinematic likelihood to read physical properties from motion and to predict high variance where motion carries no information.
    \item \looseness=-1 We will release over 20K simulated clips in counterfactual groups to enrich training data, and IPE-Real with measured ground truth for all three properties to support an evaluation free of appearance shortcuts.
    \item Across simulated and real-world benchmarks, IPE outperforms existing baselines in correlation on all three properties. On Physics 101 collisions, IPE (0.808) surpasses GPT-6 Astra (0.526) in density correlation.
\end{itemize}

\begin{figure*}[t]
  \centering
  \includegraphics[width=\textwidth]{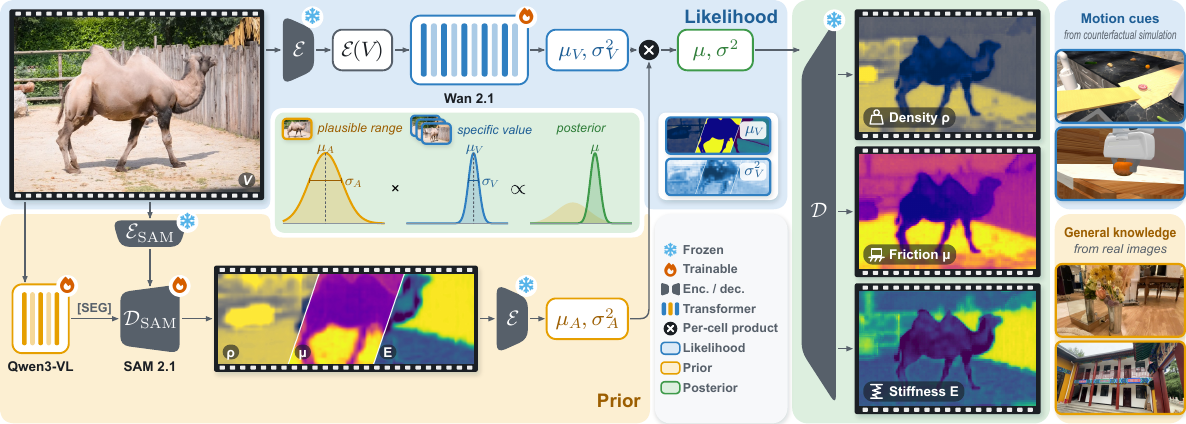}
  \vspace{-1.6em}
  \caption{\textbf{Architecture overview}. Our model encodes the video with a frozen VAE encoder, and Wan 2.1 predicts a per-cell mean and variance as the kinematic likelihood. In parallel, a Qwen3-VL token prompts the SAM 2.1 decoder to predict per-frame property maps, which the same encoder turns into the appearance prior. The frozen VAE decoder turns their per-cell product into dense property maps.
  }
  \label{fig:method}
\vspace{-0.8em}
\end{figure*}

\section{Related Work}
\label{sec:related}

\paragraph{Physical property estimation.}
Early work recovered physical properties by observing how objects move in controlled settings. Galileo~\cite{wu2015galileo} fits a physics engine to observed motion to estimate mass and friction, while Physics 101~\cite{wu2016physics} uses physical laws to learn object properties from unlabeled videos. PAC-NeRF~\cite{pacnerf} fits simulated dynamics to multi-view recordings, and PhysDreamer~\cite{physdreamer} estimates material fields from motion synthesized by a video generator. MonoPhysics~\cite{monophysics} extends simulator fitting to monocular video but still requires per-scene optimization. Appearance-based methods identify materials through dense segmentation~\cite{opensurfaces,minc,dms} or estimate properties through language-guided queries~\cite{nerf2physics}. Feed-forward models predict dense physical fields directly from appearance~\cite{vomp,pixie,physxanything,physvggt}, leaving differences between identical-looking objects unresolved. PhysGS~\cite{physgs} estimates epistemic uncertainty and updates its Bayesian posterior with additional views of a static scene. Its likelihood thus comes from appearance, while \method uses observed motion to update an appearance prior without per-scene fitting.

\vspace{-3mm}
\paragraph{Vision foundation models.}
Vision-language models such as Qwen3-VL~\cite{qwen3vl} and GPT-6 Astra~\cite{astra} answer zero-shot questions about materials. Fine-tuning on physical annotations can improve such estimates~\cite{physobjects}, but even with multiple frames the models we test struggle to rank identical-looking objects by density. IDPP~\cite{idpp} trains readout heads on DynamiCrafter~\cite{dynamicrafter} and V-JEPA 2~\cite{vjepa2} features to predict physical properties from motion, with lower accuracy on real videos than in simulation. Marigold~\cite{marigold} and DepthCrafter~\cite{depthcrafter} adapt image and video diffusion models~\cite{ldm,svd} for depth estimation~\cite{geowizard,chronodepth}, while GenCeption~\cite{genception} extends video generators to other perception tasks. We adapt a pretrained video generator to predict the mean and variance of a dense kinematic likelihood so that the update to the appearance prior reflects motion reliability.

\vspace{-3mm}
\paragraph{Physical reasoning benchmarks.}
\looseness=-1 Physics 101~\cite{wu2016physics} records videos of 101 objects with measured mass and volume. IRIS~\cite{iris} pairs high-frame-rate recordings with measured physical parameters, while IDPP~\cite{idpp} provides synthetic and real videos of the same types of interaction. Physion~\cite{physion,physionpp} tests physical outcome prediction, and PhysBench~\cite{physbench} evaluates broader physical scene understanding~\cite{intphys,mottaghi2016newtonian}. Appearance shortcuts can inflate benchmark scores~\cite{geirhos2020shortcut,mvp}, as we also observe on friction and density benchmarks. We therefore train the kinematic likelihood of \method on counterfactual groups that vary one property at fixed appearance and evaluate transfer on held-out IPE-Real recordings. In the collision recordings, filling the same tin to different masses keeps its exterior fixed while only its density changes.

\section{Method}
\label{sec:method}

Given a video, \method estimates pixel-aligned maps of three physical properties, as shown in \cref{fig:method}. We formulate this estimation as a Bayesian posterior in \cref{sec:formulation}. \cref{sec:prior} and \cref{sec:likelihood} then present its two factors, which \cref{sec:fusion} combines into the final maps.

\subsection{Probabilistic Formulation}
\label{sec:formulation}

\paragraph{Problem setup.}
Let $V$ be the input video and $y$ its pixel-aligned property map. The map holds the density $\rho$ and the Young's modulus $E$ that measures stiffness, together with the friction coefficient $\mu$ between the surface at each pixel and the surface of its contact partner.

\paragraph{Bayesian factorization.}
\looseness=-1 To estimate $y$, we form its posterior given the material appearance $A$ observed in each frame and the kinematics $K$ observed across frames, both depending on the geometry $G$ of the scene and camera. We assume motion depends on appearance only through physical properties, giving $p(K\,|\, y,A,G)=p(K\,|\, y,G)$. Bayes' rule factors the posterior into an appearance prior and a kinematic likelihood:
\begin{equation}
p(y \mid A, K, G) \;\propto\; p(y \mid A, G)\, p(K \mid y, G) .
\label{eq:bayes}
\end{equation}
The prior $p(y\,|\, A,G)$ assigns each property the plausible range of the observed material, and the likelihood $p(K\,|\, y,G)$ narrows this range when the observed motion depends on the property. For example, the deceleration of a sliding object reveals the friction coefficient between the object and the surface beneath it. We express both factors as Gaussians in the latent space of a frozen VAE, so their product in \cref{sec:fusion} is again a Gaussian.

\subsection{Appearance Prior}
\label{sec:prior}

\paragraph{Architecture.}
To estimate the prior mean from a single frame, we build on the Qwen3-VL 8B vision-language model~\cite{qwen3vl}, which reads the frame with a fixed instruction and a fixed response containing a learned output token. To decode pixel-aligned maps from this token, we follow LISA~\cite{lisa} and use an MLP to map its last-layer hidden state to a sparse prompt for the SAM 2.1 mask decoder~\cite{sam,sam2}. A separate projection of the visual-token hidden states supplies a dense prompt. The resulting regression network outputs the prior mean $\hat{y}_A(p)$ and a log variance for each property at every pixel $p$ in one forward pass.

\vspace{-2mm}

\paragraph{Prior variance.}
\looseness=-1 To make the prior width reflect the published or reference-centered range of each material, we train a second network with the same architecture under a cross-entropy loss to predict the material class probabilities $\pi_c$. For each property, class $c$ defines a uniform distribution over its published or reference-centered range, with midpoint $m_c$ and variance $\sigma_c^2$. We keep the regression output $\hat{y}_A$ as the prior mean and take the prior variance from the class mixture, which covers both the range within each class and the uncertainty about which class occupies the pixel:
\begin{equation}
\sigma_A^2 = \sum_c \pi_c \big[\sigma_c^2 + (m_c - \bar m)^2\big], \qquad \bar m = \sum_c \pi_c m_c .
\label{eq:classvar}
\end{equation}
\vspace{-8mm}   
\paragraph{Training objective.}
To learn the appearance of real materials, we train the regression network on real DL3DV~\cite{dl3dv} frames, DMS~\cite{dms} photos and 55 Open Images photos~\cite{Kuznetsova_2020}, labeling each material mask with property values from a reference lookup table. The loss is a heteroscedastic Gaussian negative log-likelihood~\cite{nix1994estimating,kendall2017uncertainties} over labeled pixels:
\begin{equation}
\mathcal{L}_A = \sum_p w_p \Big[ \frac{\big(y(p) - \hat{y}_A(p)\big)^2}{2\hat{\sigma}_A^2(p)} + \frac{1}{2}\log \hat{\sigma}_A^2(p) \Big],
\label{eq:lossA}
\end{equation}
where $y(p)$ and $\hat{y}_A(p)$ are the reference label and predicted mean at pixel $p$, and the weight $w_p$ is inversely proportional to the square root of the area of its labeled region. The predicted variance $\hat{\sigma}_A^2(p)$ downweights pixels with uncertain labels, including those near region boundaries. Lookup labels are constant within each class, so this variance reflects label noise alone, and the posterior uses $\sigma_A^2$ instead.

\begin{figure}[t]
  \centering
  \includegraphics[width=0.7\linewidth]{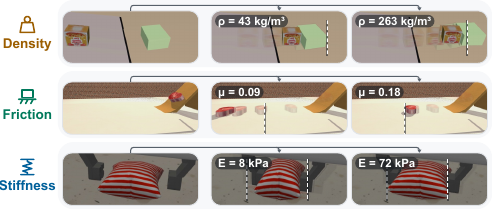}
  \vspace{-0.6em}
  \caption{\textbf{Simulated training data.} Within each counterfactual group, scene appearance remains identical while one property varies, so differences are identifiable only from motion. The left column shows the shared first frame, while remaining columns overlay frames from each clip labeled with its ground truth.}
  \label{fig:data}
\vspace{-0.8em}
\end{figure}

\begin{figure*}[t]
  \centering
  \includegraphics[width=\textwidth]{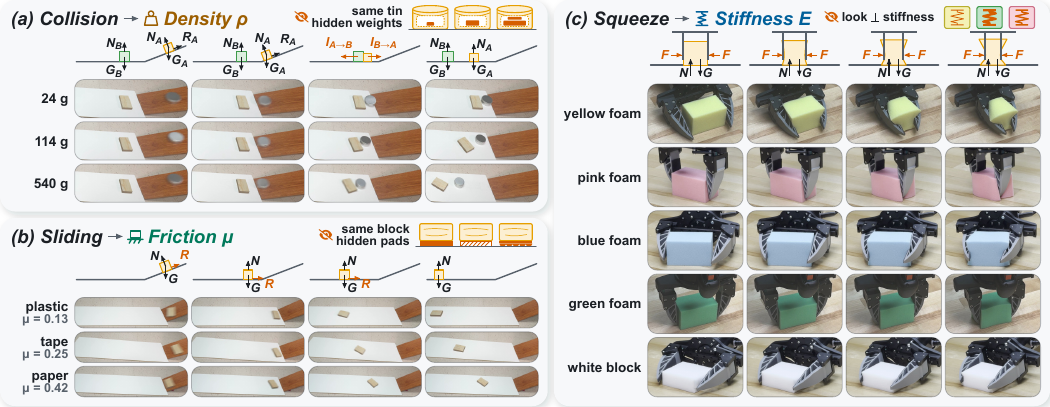}
  \vspace{-1.5em}
  \caption{\textbf{IPE-Real, our real test set.} Instruments measure ground truth for all three properties. (a) One tin holding one of eleven weighed masses slides into a reference block for density, with 3 shown. (b) One wooden block fitted with one of nine pads of measured friction underneath slides onto a board to a stop, with 3 shown, and (c) a gripper squeezes objects to maximum deformation, ordered by stiffness.}
  \label{fig:ipereal}
\vspace{-0.8em}
\end{figure*}

\subsection{Kinematic Likelihood}
\label{sec:likelihood}

\paragraph{Architecture.}
To read motion across the whole clip, we adapt the pretrained text-to-video model Wan 2.1 1.3B~\cite{wan2025} into a dense property regressor, following work on generative dense prediction~\cite{marigold,depthcrafter,genception,dift}. Its video diffusion transformer~\cite{dit} takes the latent of the RGB video and a text prompt naming the target property, and it runs a single forward pass at diffusion timestep 0 without iterative denoising~\cite{garcia2025finetuning}. To output a Gaussian for each cell and channel of the latent grid, two refinement blocks refine an initial mean $\tilde{\mu}_V$ into the mean $\mu_V$, and a variance head predicts $\log\sigma_V^2$.

\paragraph{Counterfactual mid-training.}
The prior already accounts for appearance, so the likelihood must read the properties from motion alone to keep \cref{eq:bayes} from counting appearance twice. To enforce this requirement, we adapt the model on the simulated counterfactual groups shown in \cref{fig:data} and detailed in \cref{sec:simdata}, a stage we call counterfactual mid-training. Clips in a group share the camera and the first frame but differ in one property of one object, so only motion reveals that property within the group, and appearance offers no shortcut~\cite{geirhos2020shortcut}.
In camera-only groups and outside the varied object, motion cannot reveal the property, so we redraw labels uniformly over the property range and the model learns the mean and variance of this range. On the varied object, we reweight the loss toward a uniform distribution of property values. Under this distribution, the regressed $p(y \mid K, G)$ is proportional to the likelihood $p(K \mid y, G)$ over the range, as Eq.~(\ref{eq:bayes}) requires.

\vspace{-2mm}

\paragraph{Training objective.}
To supervise the likelihood in the latent space, we render the property map of each clip as a grayscale video with a fixed linear mapping and encode it with the frozen Wan VAE into the target latent $z_y$. The objective regresses both $\mu_V$ and $\tilde{\mu}_V$ toward $z_y$ with a squared error and trains the variance head with $\beta$-NLL~\cite{seitzer2022pitfalls}:
\begin{equation}
\mathcal{L}_V = \frac{1}{N}\sum M \Big[ \lVert z_y - \mu_V \rVert^2 + \tfrac{1}{2}\lVert z_y - \tilde{\mu}_V \rVert^2 + \lambda\, \ell_\beta \Big],
\label{eq:lossV}
\end{equation}
where $\ell_\beta$ is the $\beta$-NLL of $\sigma_V^2$ on the residual of $\tilde{\mu}_V$ with $\beta = 0.5$ and the gradient to the mean stopped, and $\lambda = 0.02$. The weight $M$ applies the reweighting on the varied object and equals 1 on other labeled cells and 0 on unlabeled cells, and $N$ is the number of labeled latent cells times the channel count. See \cref{sec:supp_impl} for details.

\subsection{Posterior Inference}
\label{sec:fusion}

\paragraph{Prior in the latent space.}
To multiply the two factors, we bring the appearance prior into the latent space of the frozen VAE, where the kinematic likelihood already operates. We run the prior on each of the 81 input frames independently and average its means and class probabilities within each $8\times8$ patch that maps to one latent cell. Encoding the prior mean in the same way as the training labels gives $\mu_A$, and a first-order linearization of the encoder at the prior mean propagates $\sigma_A^2$ into latent channels that we treat as independent. The VAE encodes frame 0 alone and groups frames $4k-3$ to $4k$ into latent frame $k$. Within each group, the law of total variance combines the variance of each frame with the spread of the frame means, while frame 0 uses its own linearization slope.

\vspace{-2mm}
\paragraph{Posterior.}
In each latent cell and channel, the product of the two Gaussians~\cite{hinton2002poe} gives the posterior:
\vspace{-3mm}

\begin{equation}
\frac{1}{\sigma^2} = \frac{1}{\sigma_A^2} + \frac{1}{\sigma_V^2}, \qquad \mu = \sigma^2 \left( \frac{\mu_A}{\sigma_A^2} + \frac{\mu_V}{\sigma_V^2} \right).
\label{eq:poe}
\end{equation}
\vspace{-4mm}

Each factor contributes to the posterior mean in proportion to its precision, the inverse of its variance. When motion is informative, $\sigma_V$ is small relative to $\sigma_A$ and the posterior follows the kinematic likelihood. When motion carries little information, $\sigma_V$ is large and the posterior stays close to the appearance prior. The frozen VAE decoder turns the posterior mean into the final property maps in one pass. A small fixed floor added to the latent prior variance keeps the prior from overriding the likelihood where this variance would vanish. Apart from this floor, the variances receive no dataset-specific offset or scaling.

\section{Datasets}
\label{sec:datasets}

\begin{table}[t]
\centering
\caption{\textbf{Physical property dataset comparison.} \looseness=-1 We compare scale in clips or images (\#Samples, with \#Real real-world), whether labels are measured (Meas.), whether clips vary only one property (Cntf.), and whether they are per pixel (Pix.).}
\label{tab:datasets}
\vspace{-0.6em}
\footnotesize
\setlength{\tabcolsep}{2.4pt}
\newcommand{\no}{$\times$}
\resizebox{0.8\columnwidth}{!}{%
\begin{tabular}{@{}lrrccccccc@{}}
\toprule
Dataset & \#Samples & \#Real & Real & Meas. & Cntf. & Pix. & Density & Friction & Stiffness \\
\midrule
Physics~101~\cite{wu2016physics} & 17.4K & 17.4K & \checkmark & \checkmark & \no & \no & \checkmark & \no & \no \\
IDPP~\cite{idpp} & 36.3K & 0.3K & \checkmark & \checkmark & \no & \no & \no & \checkmark & \no \\
GAUGE~\cite{wang2026gaugemeasurementgroundedbenchmarkphysical} & 1.6K & 1.6K & \checkmark & \checkmark & \no & \no & \checkmark & \checkmark & \checkmark \\
ContPhy~\cite{zheng2024contphycontinuumphysicalconcept} & 2.0K & 0 & \no & \no & \no & \no & \checkmark & \checkmark & \no \\
CoPhy~\cite{baradel2020cophycounterfactuallearningphysical} & 286K & 0 & \no & \no & \checkmark & \no & \no & \checkmark & \no \\
ABO-8k~\cite{physvggt} & 123K & 0 & \no & \no & \no & \checkmark & \checkmark & \checkmark & \checkmark \\
\midrule
\rowcolor[gray]{0.93}
\textbf{IPE (ours)} & \textbf{860K} & \textbf{837K} & & & & & & & \\
\rowcolor[gray]{0.93}
\hspace{0.7em}IPE-Sim & 22.8K & 0 & \no & \no & \checkmark & \checkmark & \checkmark & \checkmark & \checkmark \\
\rowcolor[gray]{0.93}
\hspace{0.7em}IPE-Static & 837K & 837K & \checkmark & \no & \no & \checkmark & \checkmark & \checkmark & \checkmark \\
\rowcolor[gray]{0.93}
\hspace{0.7em}IPE-Real & 0.4K & 0.4K & \checkmark & \checkmark & \checkmark & \no & \checkmark & \checkmark & \checkmark \\
\bottomrule
\end{tabular}}
\vspace{-0.2em}
\end{table}

\begin{table*}[t]
\caption{\textbf{Results on simulated videos.} Best in bold, second underlined. ``--'' marks unsupported properties.}
\label{tab:sim}
\vspace{-0.6em}
\centering
\footnotesize
\setlength{\tabcolsep}{1.5pt}
\renewcommand{\arraystretch}{1.24}
\begin{tabular*}{\textwidth}{@{\extracolsep{\fill}}l ccc ccc ccc}
\toprule
Method & \multicolumn{3}{c}{Density $\rho$} & \multicolumn{3}{c}{Friction coefficient $\mu$} & \multicolumn{3}{c}{Stiffness $E$} \\
\cmidrule(lr){2-4}\cmidrule(lr){5-7}\cmidrule(l){8-10}
 & Pearson $r\!\uparrow$ & ALDE$\downarrow$ & Pair acc.$\uparrow$ & Pearson $r\!\uparrow$ & ALDE$\downarrow$ & Pair acc.$\uparrow$ & Pearson $r\!\uparrow$ & ALDE$\downarrow$ & Pair acc.$\uparrow$ \\
\midrule
NeRF2Physics~\cite{nerf2physics} & 0.249 & 0.672 & 0.477 & 0.156 & 0.289 & 0.643 & 0.132 & 1.664 & 0.483 \\
PhysGS~\cite{physgs} & -- & -- & -- & $-$0.090 & 0.317 & 0.500 & 0.203 & 5.135 & 0.509 \\
IDPP~\cite{idpp} & -- & -- & -- & 0.614 & 0.445 & 0.857 & -- & -- & -- \\
Qwen3-VL 8B~\cite{qwen3vl} & 0.224 & 0.576 & \underline{0.518} & $-$0.076 & 0.943 & 0.333 & 0.021 & 1.703 & 0.478 \\
Qwen3-VL 32B~\cite{qwen3vl} & 0.145 & 0.614 & 0.508 & $-$0.074 & 1.728 & 0.333 & 0.202 & 1.061 & 0.506 \\
Cosmos-Reason2 32B~\cite{cosmosreason1} & 0.016 & 3.148 & 0.497 & 0.103 & 1.198 & 0.429 & 0.276 & 3.067 & 0.519 \\
InternVL3.5 8B~\cite{internvl35} & 0.269 & 0.583 & 0.463 & 0.042 & 0.286 & 0.556 & 0.010 & 1.142 & 0.487 \\
GPT-6 Astra~\cite{astra} & \underline{0.689} & \underline{0.391} & \underline{0.518} & \underline{0.761} & \textbf{0.198} & \underline{0.929} & \underline{0.470} & \underline{0.902} & \underline{0.651} \\
\midrule
\method & \textbf{0.871} & \textbf{0.268} & \textbf{0.720} & \textbf{0.785} & \underline{0.208} & \textbf{1.000} & \textbf{0.763} & \textbf{0.404} & \textbf{0.897} \\
\bottomrule
\end{tabular*}
\end{table*}
\begin{table*}[t]
\caption{\textbf{Results on real videos.} Best in bold, second underlined. ``--'' marks unsupported properties.}
\label{tab:real}
\vspace{-0.6em}
\centering
\footnotesize
\setlength{\tabcolsep}{1.5pt}
\renewcommand{\arraystretch}{1.24}
\begin{tabular*}{\textwidth}{@{\extracolsep{\fill}}l cccc cccc cc}
\toprule
Method & \multicolumn{4}{c}{Density $\rho$} & \multicolumn{4}{c}{Friction coefficient $\mu$} & \multicolumn{2}{c}{Stiffness $E$} \\
\cmidrule(lr){2-5}\cmidrule(lr){6-9}\cmidrule(l){10-11}
 & \multicolumn{2}{c}{Physics 101} & \multicolumn{2}{c}{IPE-Real} & \multicolumn{2}{c}{IDPP} & \multicolumn{2}{c}{IPE-Real} & \multicolumn{2}{c}{IPE-Real} \\
\cmidrule(lr){2-3}\cmidrule(lr){4-5}\cmidrule(lr){6-7}\cmidrule(lr){8-9}\cmidrule(l){10-11}
 & Pearson $r\!\uparrow$ & ALDE$\downarrow$ & Pearson $r\!\uparrow$ & ALDE$\downarrow$ & Rel AUC$\uparrow$ & ALDE$\downarrow$ & Pearson $r\!\uparrow$ & ALDE$\downarrow$ & Pearson $r\!\uparrow$ & ALDE$\downarrow$ \\
\midrule
NeRF2Physics~\cite{nerf2physics} & 0.093 & 0.528 & 0.209 & 0.585 & 0.614 & 0.289 & $-$0.173 & 0.159 & 0.426 & 1.921 \\
PhysGS~\cite{physgs} & -- & -- & -- & -- & 0.589 & 0.331 & $-$0.019 & 0.163 & 0.143 & 3.605 \\
IDPP~\cite{idpp} & -- & -- & -- & -- & 0.585 & 0.563 & 0.423 & 0.221 & -- & -- \\
Qwen3-VL 8B~\cite{qwen3vl} & 0.424 & 0.313 & $-$0.029 & 0.872 & 0.462 & 0.683 & $-$0.323 & 0.174 & 0.125 & 0.554 \\
Qwen3-VL 32B~\cite{qwen3vl} & $-$0.082 & 0.627 & 0.122 & 0.878 & 0.516 & 2.040 & 0.146 & 0.266 & 0.086 & 0.610 \\
Cosmos-Reason2 32B~\cite{cosmosreason1} & 0.300 & 1.743 & 0.139 & 0.892 & 0.515 & 0.385 & $-$0.095 & 0.357 & 0.315 & 0.888 \\
InternVL3.5 8B~\cite{internvl35} & 0.130 & 0.409 & $-$0.065 & 0.442 & 0.638 & \underline{0.210} & $-$0.040 & 0.173 & 0.213 & 0.674 \\
GPT-6 Astra~\cite{astra} & \underline{0.526} & \underline{0.307} & \underline{0.403} & \underline{0.436} & \underline{0.780} & 0.284 & \underline{0.450} & \textbf{0.131} & \underline{0.533} & \underline{0.505} \\
\midrule
\method & \textbf{0.808} & \textbf{0.228} & \textbf{0.884} & \textbf{0.249} & \textbf{0.913} & \textbf{0.186} & \textbf{0.599} & \underline{0.154} & \textbf{0.645} & \textbf{0.307} \\
\bottomrule
\end{tabular*}
\vspace{-0.8em}
\end{table*}
\begin{table*}[t]
\caption{\textbf{Results on static images.} Best in bold, second underlined. ``--'' marks unsupported properties.}
\label{tab:static}
\vspace{-0.6em}
\centering
\footnotesize
\setlength{\tabcolsep}{1.55pt}
\renewcommand{\arraystretch}{1.24}
\resizebox{\textwidth}{!}{%
\begin{tabular}{l cccc cccc cccc}
\toprule
Method & \multicolumn{4}{c}{Density $\rho$} & \multicolumn{4}{c}{Friction coefficient $\mu$} & \multicolumn{4}{c}{Stiffness $E$} \\
\cmidrule(lr){2-5}\cmidrule(lr){6-9}\cmidrule(l){10-13}
 & \multicolumn{2}{c}{DL3DV} & \multicolumn{2}{c}{DMS} & \multicolumn{2}{c}{DL3DV} & \multicolumn{2}{c}{DMS} & \multicolumn{2}{c}{DL3DV} & \multicolumn{2}{c}{DMS} \\
\cmidrule(lr){2-3}\cmidrule(lr){4-5}\cmidrule(lr){6-7}\cmidrule(lr){8-9}\cmidrule(lr){10-11}\cmidrule(l){12-13}
 & Pearson $r\!\uparrow$ & ALDE$\downarrow$ & Pearson $r\!\uparrow$ & ALDE$\downarrow$ & Pearson $r\!\uparrow$ & ALDE$\downarrow$ & Pearson $r\!\uparrow$ & ALDE$\downarrow$ & Pearson $r\!\uparrow$ & ALDE$\downarrow$ & Pearson $r\!\uparrow$ & ALDE$\downarrow$ \\
\midrule
NeRF2Physics~\cite{nerf2physics} & 0.124 & 0.403 & 0.209 & 0.551 & $-$0.110 & 0.176 & $-$0.001 & 0.139 & 0.105 & 2.760 & 0.205 & 2.549 \\
PhysGS~\cite{physgs} & -- & -- & -- & -- & \underline{0.280} & \underline{0.145} & 0.031 & 0.149 & 0.165 & 1.548 & 0.173 & 1.471 \\
IDPP~\cite{idpp} & -- & -- & -- & -- & $-$0.052 & 0.562 & $-$0.031 & 0.782 & -- & -- & -- & -- \\
Qwen3-VL 8B~\cite{qwen3vl} & 0.202 & 1.058 & 0.152 & 1.000 & 0.100 & 0.187 & 0.040 & 0.226 & 0.240 & 1.631 & 0.114 & 1.471 \\
Qwen3-VL 32B~\cite{qwen3vl} & 0.190 & 2.078 & 0.066 & 1.883 & 0.090 & 0.285 & 0.084 & 0.183 & 0.434 & \underline{1.393} & 0.175 & 1.463 \\
Cosmos-Reason2 32B~\cite{cosmosreason1} & 0.230 & 2.395 & 0.101 & 2.189 & 0.133 & 0.203 & $-$0.065 & 0.295 & 0.267 & 1.849 & 0.033 & 1.520 \\
InternVL3.5 8B~\cite{internvl35} & 0.268 & 0.422 & 0.122 & \underline{0.416} & 0.061 & 0.217 & 0.021 & 0.160 & 0.331 & 1.842 & 0.242 & 1.440 \\
GPT-6 Astra~\cite{astra} & \underline{0.628} & \underline{0.300} & \underline{0.387} & 0.425 & 0.272 & 0.153 & \underline{0.245} & \underline{0.135} & \underline{0.573} & \textbf{1.045} & \underline{0.565} & \underline{1.099} \\
\midrule
\method & \textbf{0.703} & \textbf{0.243} & \textbf{0.655} & \textbf{0.263} & \textbf{0.769} & \textbf{0.081} & \textbf{0.588} & \textbf{0.066} & \textbf{0.728} & 1.611 & \textbf{0.755} & \textbf{1.004} \\
\bottomrule
\end{tabular}}
\vspace{-0.5em}
\end{table*}

\begin{figure*}[t]
  \centering
  \includegraphics[width=\textwidth]{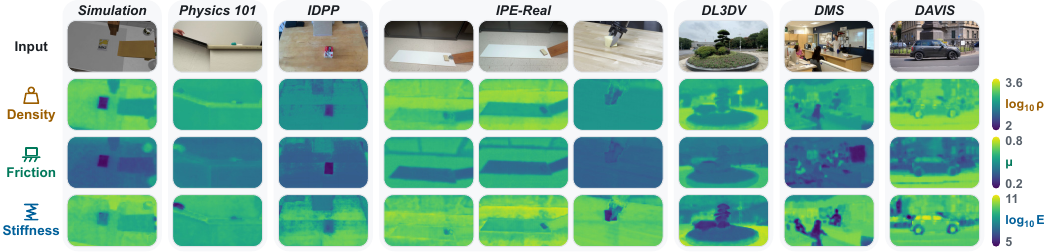}
  \vspace{-1.5em}
  \caption{\textbf{Dense property maps across scenes.} The same model outputs density, friction and stiffness maps on simulation, Physics~101, IDPP, IPE-Real, DL3DV, DMS photos and in-the-wild DAVIS videos, with one color scale per property shared by all columns.}
  \label{fig:qual}
\vspace{-0.8em}
\end{figure*}

We train and evaluate \method on both synthetic and real data. We consider three physical interactions, collision, sliding, and squeezing, whose motion depends on density, friction, and stiffness, respectively. No existing dataset provides both counterfactual groups and per-pixel labels (\cref{tab:datasets}), so we build three datasets of our own and use public benchmarks only for evaluation. The simulated IPE-Sim trains the kinematic likelihood, and IPE-Static trains the appearance prior on labeled public images. Held-out splits of both test \method, and real videos from public benchmarks and our IPE-Real recordings test it under real-world motion.

\vspace{-4mm}
\paragraph{Public benchmarks.}
For comparison with prior work, we evaluate on two public benchmarks as published. Physics~101~\cite{wu2016physics} provides \numPOneClips{} ramp collision clips with density from weighed mass and measured volume, and we leave out its other scenarios, whose interactions our setups do not cover. IDPP~\cite{idpp} provides real sliding videos with friction coefficients measured by a spring scale. DAVIS~\cite{davis2017} videos have no ground truth, so we use them only for the qualitative figures.

\vspace{-4mm}
\paragraph{IPE-Sim.}
\label{sec:simdata}
IPE-Sim trains the kinematic likelihood with over 20,000 simulated clips in counterfactual groups. We simulate homogeneous objects in RoboCasa~\cite{robocasa} kitchens with MuJoCo~\cite{mujoco} and render 81-frame clips at $832\times 480$ and 16~fps with per-pixel property labels. Each group in \cref{fig:data} fixes the scene setup and first frame and varies one property, so its clips differ only in motion. Objects slide down a ramp into a reference block for density or onto a board for friction, and a gripper squeezes soft objects with a fixed force for stiffness. Friction depends on both contact surfaces, so the friction label is the coefficient of the object and board pair. Camera-only groups move only the handheld camera, so identical clips carry different labels and teach the likelihood to predict the full property range when no object moves. Scene factors, from lighting to object mass, are randomized across groups. Disjoint held-out groups test each property on unseen objects and scenes. The friction test groups use an earlier low-friction ramp and coefficients up to 1.10, beyond the training maximum of 0.61, to test extrapolation to higher friction.

\vspace{-4mm}
\paragraph{IPE-Static.}
IPE-Static trains the appearance prior with 10,185 handheld DL3DV scenes of 81 frames each and 11,784 DMS photos, plus 55 Open Images photos~\cite{Kuznetsova_2020} of materials it rarely covers, sampling one frame or photo per training sample. Pixels receive material classes from the human masks of DMS and from SAM~3~\cite{sam3} pseudo-masks on DL3DV, and a material lookup table maps each class to reference values of all three properties. Real images let the prior learn real material appearance, and the lookup table turns material masks into dense labels at scale. Held-out DL3DV scenes and DMS photos with the same reference labels form the static test set in \cref{tab:static}.

\vspace{-4mm}
\paragraph{IPE-Real.}
\label{sec:ipereal}
IPE-Real evaluates \method on 364 real clips with physically measured ground truth, recorded in the three setups of \cref{fig:ipereal} so that only the interaction reveals the property. In 110 collision clips, one tin holding one of eleven weighed masses slides down a ramp into a reference block. In 90 sliding clips, one wooden block fitted with one of nine hidden bottom pads of measured friction slides to a stop on a board. Both setups keep the object's appearance unchanged, so only the hidden mass or pad differs between clips. In 164 squeeze clips, a gripper compresses five visually distinct foam blocks whose stiffness we measure with compression tests. Their appearance is decoupled from their stiffness, so this setup also removes the appearance shortcut. Further recording details are in \cref{sec:supp_data}.
\vspace{-3mm}
\section{Experiments}
\label{sec:experiments}

\begin{table*}[t]
\caption{\textbf{Each branch alone and Bayesian fusion.} Pearson $r$, with pair accuracy in $\dagger$ columns and Rel AUC in $\ddagger$ columns.}
\label{tab:ablation}
\vspace{-0.6em}
\centering
\small
\setlength{\tabcolsep}{4pt}
\resizebox{\textwidth}{!}{%
\begin{tabular}{l cccc cccc ccc c}
\toprule
 & \multicolumn{4}{c}{Density $\rho$} & \multicolumn{4}{c}{Friction coefficient $\mu$} & \multicolumn{3}{c}{Stiffness $E$} & \\
\cmidrule(lr){2-5}\cmidrule(lr){6-9}\cmidrule(lr){10-12}
Variant & DL3DV & Sim. & Physics~101 & IPE-Real$^\dagger$ & DL3DV & Sim. & IDPP$^\ddagger$ & IPE-Real$^\dagger$ & DL3DV & Sim. & IPE-Real$^\dagger$ & Real mean \\
\midrule
Appearance prior only & \textbf{0.776} & 0.424 & 0.271 & 0.679 & \textbf{0.815} & $-$0.036 & 0.583 & 0.532 & \textbf{0.817} & 0.071 & 0.661 & 0.642 \\
Kinematic likelihood only & 0.155 & \textbf{0.900} & 0.800 & 0.846 & 0.356 & \textbf{0.890} & 0.899 & 0.697 & 0.184 & \textbf{0.778} & 0.839 & 0.597 \\
\midrule
\method (Bayesian fusion) & 0.703 & 0.871 & \textbf{0.808} & \textbf{0.874} & 0.769 & 0.785 & \textbf{0.913} & \textbf{0.714} & 0.728 & 0.763 & \textbf{0.880} & \textbf{0.799} \\
\bottomrule
\end{tabular}}
\vspace{-1.2em}
\end{table*}

Our experiments show that \method{} recovers physical properties from motion where appearance alone fails, and that this ability transfers from simulation to real videos. We compare with existing methods in \cref{sec:comparison} and then ablate its appearance and kinematic branches in \cref{sec:ablation}.

\subsection{Implementation Details}
\label{sec:impl}
\method{} is one probabilistic model whose prior and likelihood come from separately trained networks, the appearance branch and the kinematic branch. Training each branch on its own cue keeps appearance from being counted twice (\cref{sec:formulation}), and Bayesian fusion joins the two branches without trainable parameters. The appearance branch trains for 6,000 steps with batch size 32 on IPE-Static plus 55 Open Images photos of materials it rarely covers. The kinematic branch is fully fine-tuned from Wan 2.1 1.3B with global batch size 16 in three stages of 4,000, 2,000 and 2,000 steps, the last on the complete IPE-Sim data of \cref{sec:simdata}. Further details are in \cref{sec:supp_impl}.

\subsection{Evaluation Protocol}
\label{sec:setup}
\paragraph{Metrics.}
Our metrics test how well a method orders objects by each property and how close its values come to the ground truth. Each method outputs one value per object, and we read the value of \method{} from its map inside the object or region mask. Physical properties span orders of magnitude, so for continuous ground truth we report, in log space, the Pearson correlation $r$ and the absolute log difference error (ALDE)~\cite{nerf2physics}. On IDPP, we report Rel AUC, the ROC area~\cite{fawcett2006roc} for judging which of two objects has the higher friction coefficient. Pair accuracy is the fraction of clip pairs with different ground truth that a method orders correctly, with half credit for ties. Simulated pairs share a counterfactual group and camera, so only motion orders them. On IPE-Real, all collision clips and all sliding clips are paired, while squeeze pairs share the position group and camera. Confidence intervals are in \cref{tab:ci_sim,tab:ci_real,tab:ci_static}.

\paragraph{Baselines.}
We compare with vision-language models and physical property estimators. The vision-language models are open models of 8B to 32B parameters~\cite{qwen3vl,cosmosreason1,internvl35} and GPT-6 Astra~\cite{astra}, the strongest closed model. Each receives 8 uniformly sampled frames per clip and a prompt that names the object and the property without task hints, with static regions outlined in red. We exclude unparseable or non-positive JSON answers from scoring. The estimators expect static scenes, so we run NeRF2Physics~\cite{nerf2physics} on each frame and PhysGS~\cite{physgs} on a single view.

\subsection{Comparison with Existing Methods}
\label{sec:main}\label{sec:comparison}
\paragraph{Results on simulated videos.}
\method{} orders the simulated clips of \cref{tab:sim} more accurately than all baselines on every property. It reaches pair accuracies of \numSimPairRhoAcc{}, \numSimPairMuAcc{} and \numSimPairEAcc{} on density, friction and stiffness. Vision-language models stay near chance on density, where GPT-6 Astra reaches only \numSimAstraPairRho{}, while Astra is the strongest baseline on friction and stiffness at \numSimAstraPairMu{} and \numSimAstraPairE{}. Only \method{} orders identical-looking objects by density well above chance.

\paragraph{Results on real videos.}
The advantage carries over to the real videos of \cref{tab:real}. \method{} surpasses GPT-6 Astra on Physics~101 with a Pearson $r$ of \numPOneIPE{} against \numPOneAstra{} and on IDPP with a Rel AUC of \numIDPPIPE{} against \numIDPPAstra{}. On IPE-Real, it reaches a Pearson $r$ of \numIPERhoIPE{} against \numIPERhoAstra{} on density and \numIPEMuIPE{} against \numIPEMuAstra{} on friction, and GPT-6 Astra has the lower friction ALDE at \numIPEMuAldeAstra{} against \numIPEMuAldeIPE{}. \txtRealStiff{} \method{} thus ranks real objects better than all baselines, while GPT-6 Astra estimates the absolute friction scale on IPE-Real slightly more closely.\looseness=-1

\paragraph{Results on static images.}
Without motion, \method{} relies mainly on its appearance branch and still leads. On the held-out IPE-Static images of \cref{tab:static}, it achieves the highest Pearson $r$ in all six columns and the lowest ALDE in all but DL3DV stiffness, so it stays reliable when nothing moves.

\paragraph{Qualitative results.}
\cref{fig:qual} shows dense maps of all three properties from one model with unchanged settings, from simulated clips to in-the-wild DAVIS videos. Across all sources, property boundaries follow object outlines. Materials in every scene also take physically plausible values, as the squeezed foam block and the people in DMS appear softer than tables and floors, the car in DAVIS stiffer than the road, and the planted bed in DL3DV softer and lighter than the surrounding pavement.

\subsection{Ablation Studies}
\label{sec:ablation}
Our ablations test whether the two branches are complementary and whether fusion follows the kinematic branch when appearance is uninformative, as Sec.~\ref{sec:formulation} predicts.

\paragraph{Contribution of each branch.}
Fusion gives the best overall accuracy. Under the same readout in \cref{tab:ablation}, it has the highest mean across the \numAbMeanCols{} real-data columns at \numAbMeanFus{}, against \numAbMeanPrior{} for the appearance branch and \numAbMeanLik{} for the kinematic branch. The appearance branch alone reaches \numAbPriorDLLo{} to \numAbPriorDLHi{} on static DL3DV but only \numAbPriorIDPP{} on IDPP, where friction must be read from sliding, and the kinematic branch alone falls to \numAbLikDLLo{} to \numAbLikDLHi{} on static DL3DV. Fusion beats both branches with paired bootstrap intervals that exclude zero on \numAbColsBoth{} columns, namely the IPE-Real density and stiffness pairs. \txtAbStiff{} Each branch thus covers the failure of the other branch.

\paragraph{Fusion under identical appearance.}
Within a counterfactual group, the appearance branch cannot tell clips apart, so fusion should follow the kinematic branch, as \cref{eq:bayes} predicts. It does so on density at \numIdFusRho{} against \numIdLikRho{} and on stiffness at \numIdFusE{} against \numIdLikE{}. The gap is larger on simulated friction at \numIdFusMu{} against \numIdLikMu{}. After training on real photos, the appearance branch overestimates simulated surface friction, and fusion inherits part of this bias. \txtIdPriorFail{} The friction gap thus comes from the domain gap of the appearance branch on simulation.

\vspace{-0.4em}
\section{Conclusion}
\label{sec:conclusion}

We presented \method{}, which estimates dense maps of physical properties from video by fusing an appearance prior with a kinematic likelihood in a shared latent space.
Unlike methods that read properties from appearance alone, it separates identical-looking objects by how they move.
On real videos, it ranks objects more accurately than all baselines, including GPT-6 Astra, and it remains effective on static images.
We will release IPE-Sim and IPE-Real to support research on estimating physical properties from video.

\vspace{-0.6em}
\paragraph{Limitations.}
The kinematic branch of \method{} transfers from simulation to real videos, but two limitations remain.
First, motion reveals a property only when objects physically interact, so in videos without such interaction the estimates stay close to the appearance prior.
Second, the kinematic branch learns from simulated motion in a limited speed range, so its estimates can degrade for faster motion.
Training the kinematic branch on wider simulated interactions and on more real videos with measured properties, such as IPE-Real, is a promising way to address both limitations.

\section*{Acknowledgments}
This work was supported by the AMD University Program (AUP), which provided AMD Instinct MI300X GPUs through the AMD Developer Cloud.
This work also used the VISION supercomputer of the Texas A\&M University System.
We thank Rebecca Friesen, Cynthia Hipwell, and their groups for access to the compression rig used in our stiffness measurements.

{
    \small
    \bibliographystyle{assets/plainnat}
    \bibliography{paper}
}

\clearpage
\beginappendix
\makeatletter\setlength{\@dblfptop}{0pt}\makeatother

This appendix provides the following:
\begin{itemize}\setlength{\itemsep}{0pt}\setlength{\parskip}{0pt}
\item Section~\ref{sec:supp_data} details the construction of IPE-Sim, IPE-Real and IPE-Static, including the measurement devices that provide the ground truth of IPE-Real.
\item Section~\ref{sec:supp_impl} details the appearance prior, its variance, the kinematic likelihood and posterior inference.
\item Section~\ref{sec:supp_eval} presents the evaluation protocol, including the metrics, the test sets, the baselines, the confidence intervals and the significance test.
\item Section~\ref{sec:supp_qual} presents more qualitative results of \method and compares its property maps with the dense maps of NeRF2Physics~\cite{nerf2physics} and PhysGS~\cite{physgs}.
\item Section~\ref{sec:supp_results} reports additional experiments, namely GPT-6 Astra~\cite{astra} at higher reasoning effort, Qwen3-VL 8B~\cite{qwen3vl} with more input frames, a comparison with a frozen-feature readout, an ablation of counterfactual mid-training and an analysis of Bayesian fusion.
\end{itemize}
\smallskip\noindent For more video results and comparisons, see our webpage at \url{https://inverse-physics-engine.github.io}.

\section{Dataset Details}
\label{sec:supp_data}
In this section, we detail the three datasets of our own. We describe the synthetic IPE-Sim, the real-world IPE-Real with the measurement of its labels and the real-world IPE-Static, and end with the statistics of IPE-Sim and IPE-Static.

\paragraph{IPE-Sim.}
We simulate the clips of IPE-Sim in counterfactual groups, so that the kinematic branch reads properties from motion alone. All clips are simulated with MuJoCo~3.14.0~\cite{mujoco} at a time step of 0.002\,s in RoboCasa~\cite{robocasa}. Each counterfactual group fixes the scene, the camera and the first frame, and varies one property of one object across its clips, so the clips of a group differ only in motion. Camera-only groups move the handheld camera and keep every object still, so their motion reveals no property. The training set has 6{,}308 collision clips for density, 8{,}334 sliding clips for friction, 4{,}764 squeeze clips for stiffness and 2{,}396 camera-only clips. In collision, an object slides down a ramp of 10 or 20 degrees into one of two reference blocks. In sliding, an object slides down a ramp onto a board with one of eight covers. In squeeze, a parallel-jaw gripper grasps a soft object from above, at an angle or from the side. The objects are 927 generated collision instances in 36 categories with masses from 0.088\,g to 1.42\,kg, 292 sliding meshes in 53 categories and 224 squeeze assets on 81 deformable meshes in 30 categories. Every clip is rendered with per-pixel labels of its properties. The training labels span densities from 5.0 to 10{,}990\,kg/m$^3$, pair friction coefficients from 0.080 to 0.609 and Young's moduli from 4.6\,kPa to 3.76\,MPa. The test labels span densities from 5.2 to 10{,}850\,kg/m$^3$, friction coefficients from 0.081 to 1.095 and Young's moduli from 4.6\,kPa to 2.7\,MPa.

\begin{figure*}[t]
\centering
\includegraphics[width=\textwidth]{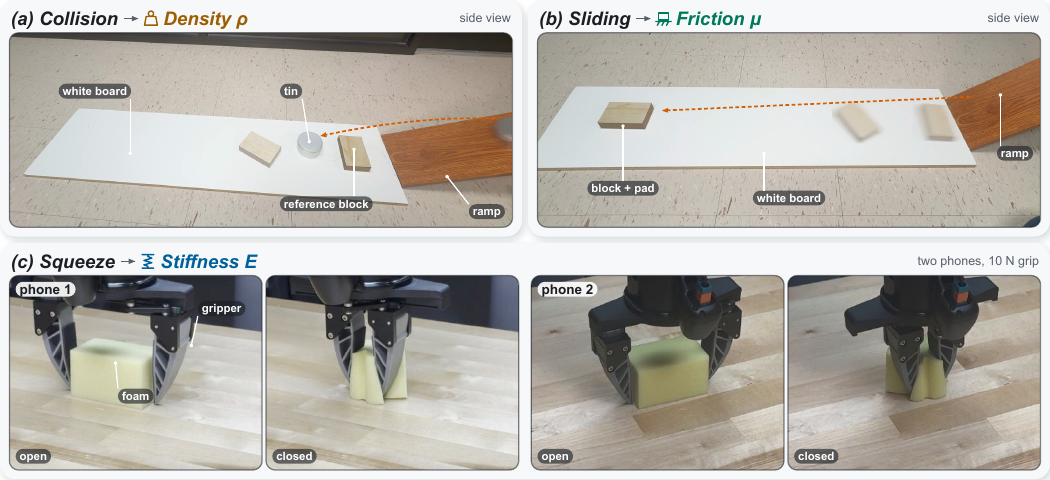}
\caption{\textbf{Recording setups of IPE-Real.} We film the three interactions with phones from different camera viewpoints.}
\label{fig:supp_rig}
\vspace{-4pt}
\end{figure*}

\paragraph{IPE-Real.}
As mentioned in \cref{sec:ipereal}, IPE-Real tests \method on real videos with physically measured ground truth. We film its clips with phones in the three setups of \cref{fig:supp_rig}. Collision and sliding clips are filmed from the side with an iPhone 15 Pro Max at $1920\times 1080$ pixels and about 30\,fps, and the model reads 81 frames of each clip at $832\times 480$. Object masks in IPE-Real come from SAM~2.1~\cite{sam2} video tracking. The look of the object stays fixed in collision and sliding and is unrelated to the measured property in squeeze, so only the interaction reveals the property. IPE-Real has 364 clips, namely 110 collision clips for density, 90 sliding clips for friction and 164 squeeze clips for stiffness.

\begin{figure*}[t]
\centering
\includegraphics[width=\textwidth]{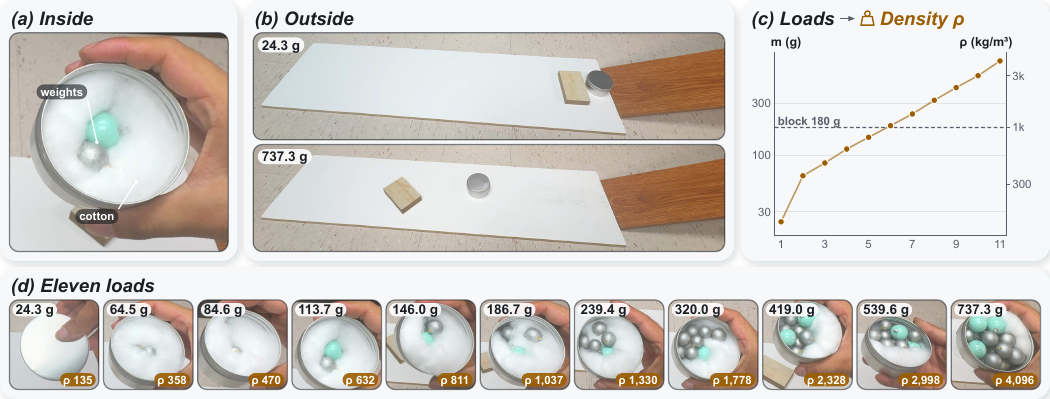}
\caption{\textbf{Hidden loads of the collision tin.} \looseness=-1 The weights sit in cotton inside the closed tin, so all eleven loads look the same from outside.}
\label{fig:supp_tin}
\end{figure*}

\paragraph{Collision Setup.}
\looseness=-1 For collision, we record a tin that slides into a reference block and carries a load that the camera cannot see. The tin has a volume of 180\,mL and holds one of eleven loads in cotton, as \cref{fig:supp_tin} shows. With its load, the closed tin weighs 24.3\,g to 737.3\,g in total, which gives densities from 135 to 4{,}096\,kg/m$^3$. It slides down a wooden ramp and hits a reference block of $12.5\times7.6\times2.5$\,cm, which we put back at a marked position before every clip. IPE-Real has 10 clips for each load, 110 in total. Only the hidden load differs between clips.

\begin{figure*}[t]
\centering
\includegraphics[width=\textwidth]{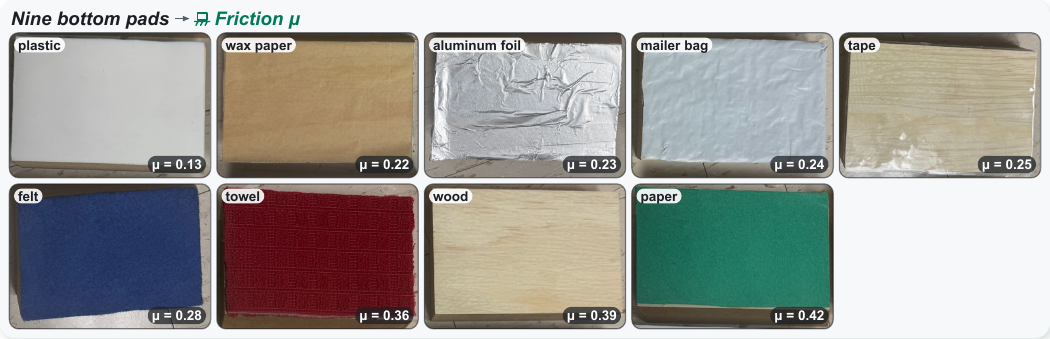}
\caption{\textbf{Bottom pads of the sliding block.} Each pad covers the bottom of the block and is hidden from the camera.}
\label{fig:supp_pads}
\end{figure*}

\paragraph{Sliding Setup.}
For sliding, each clip shows a wooden block that slides to a stop on a board, and the bottom of the block carries one of the nine pads of \cref{fig:supp_pads}, with measured friction coefficients on the board from 0.128 to 0.420. IPE-Real has 10 clips for each pad, 90 in total. Only the hidden pad differs between clips.

\paragraph{Squeeze Setup.}
The squeeze clips use foam blocks of measured Young's modulus. The colors of the foam blocks are unrelated to their stiffness. A force-controlled gripper squeezes five foam blocks with a grip force of 10\,N, and their Young's moduli range from 12.1 to 51.2\,kPa. Two phones film them in 17 position groups, 164 clips in total.

\begin{figure}[t]
\centering
\begin{minipage}{0.6\linewidth}
\includegraphics[width=0.336\linewidth]{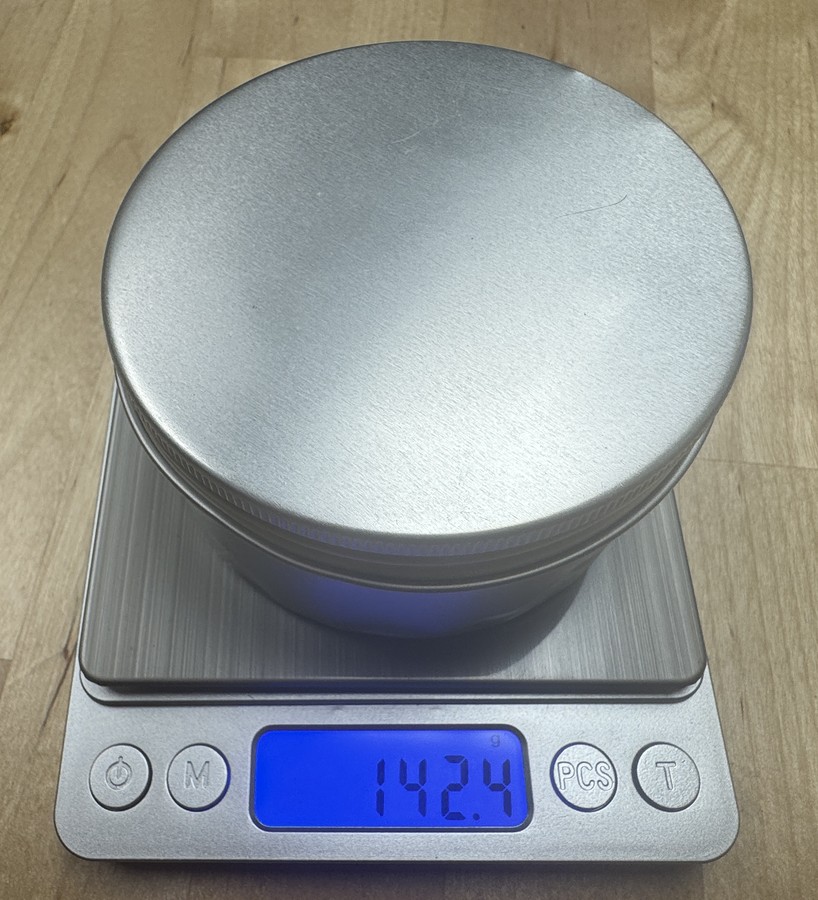}\hfill
\includegraphics[width=0.655\linewidth]{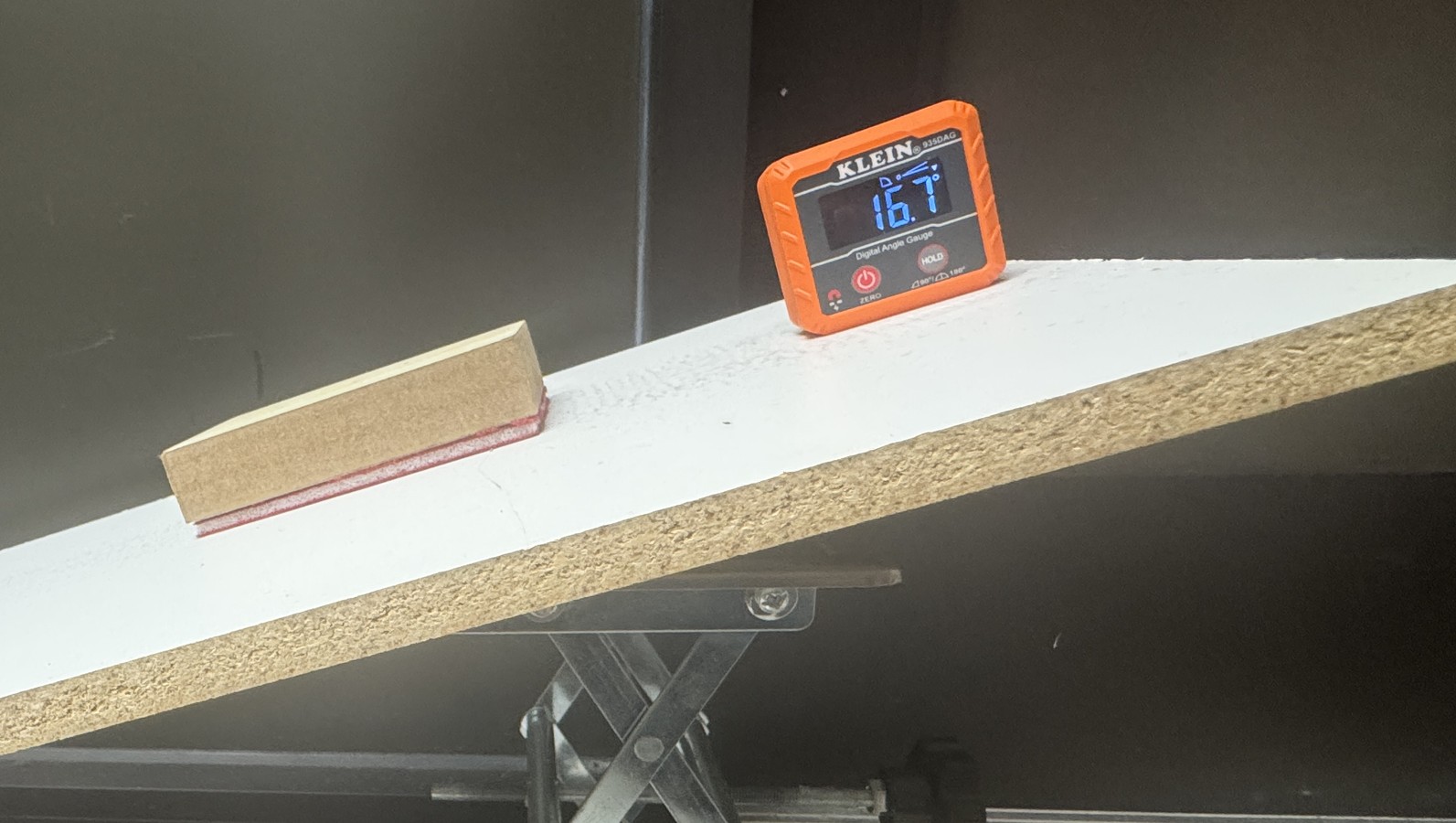}\par\vspace{2pt}
\includegraphics[width=\linewidth]{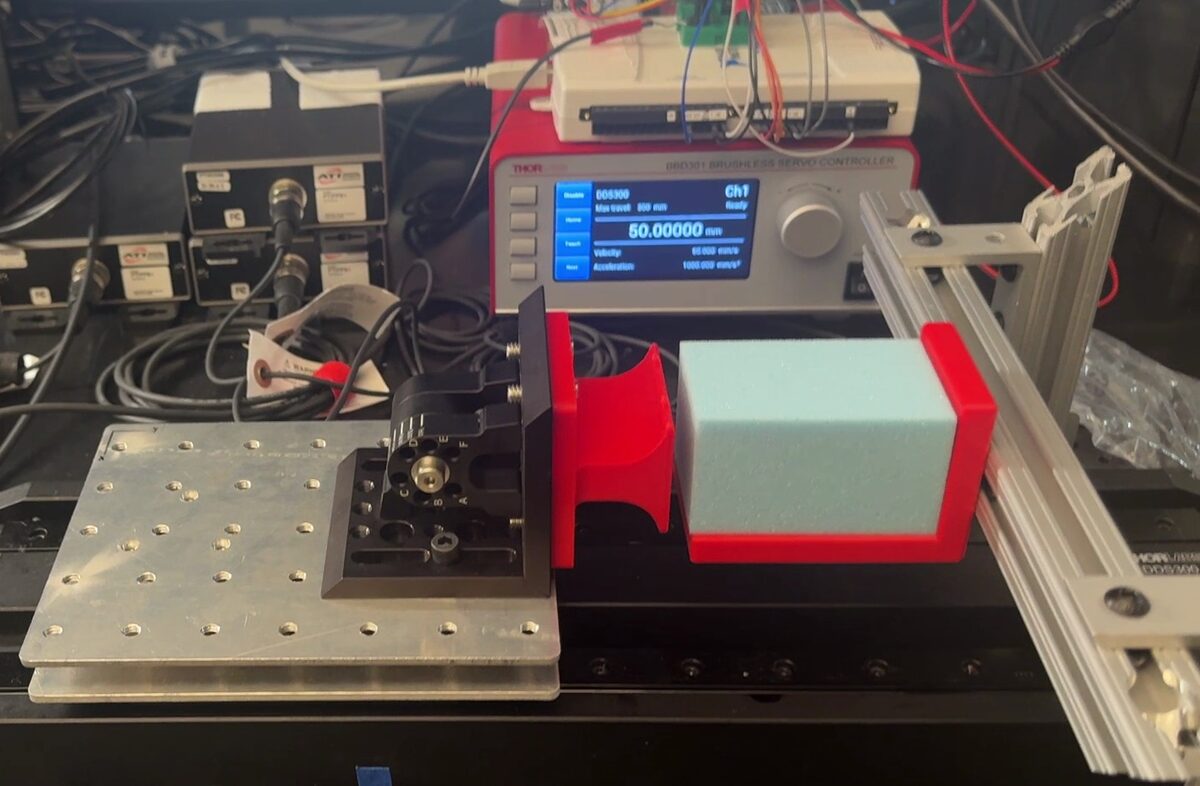}
\end{minipage}
\caption{\textbf{Measurement instruments.} Top left, the closed tin on a digital scale. Top right, the block with a pad on the tilted board and a digital angle gauge. Bottom, the compression rig with a Thorlabs DDS300 stage, an ATI Nano43 six-axis force/torque sensor and an NI PCIe-6353 acquisition card.}
\label{fig:supp_measure_rho_mu}
\label{fig:supp_instrument}
\end{figure}

\paragraph{Ground-Truth Measurement.}
\looseness=-1 We measure the same tin, pads and foam blocks that appear in the clips. For density, as shown in \cref{fig:supp_measure_rho_mu}, we weigh each loaded, closed tin on a digital scale and divide its total mass by the tin volume. For friction, we compute each pad--board friction coefficient as the tangent of the angle at which the block starts to slide, measured with the digital angle gauge shown in \cref{fig:supp_measure_rho_mu}, so the measured value is the static friction coefficient. For stiffness, we estimate each foam block's Young's modulus from a linear fit to its compressive stress--strain curve up to 10\% strain, using measurements from the compression rig shown in \cref{fig:supp_instrument}.

\paragraph{IPE-Static.}
\looseness=-1 To train the appearance branch on real material appearance, we collect IPE-Static, a set of real images with dense material labels. Its scenes come from DL3DV~\cite{dl3dv} with pseudo-masks from SAM~3~\cite{sam3}, and its photos from DMS~\cite{dms} with human masks. From each DL3DV scene we take 81 evenly spaced frames, and SAM~3 segments every frame with prompts of material phrases that map to material classes. These frames and the DMS photos are cropped and resized to $832\times 480$. Each of the 46 material classes of \cref{tab:supp_classranges} has one reference value of each property from the Cambridge University Engineering Department Materials Data Book~\cite{cued2003databook} and the Engineering ToolBox~\cite{engineeringtoolbox}. The static test set shares no scene or photo with the training data.

\paragraph{Dataset Statistics.}
IPE-Sim has 22{,}795 clips. Its training split holds 21{,}802 clips, and its held-out test split holds 993 clips, 480 for density, 153 for friction and 360 for stiffness. For training, IPE-Static has 10{,}185 DL3DV scenes and 11{,}784 DMS photos. Its test set has 755 labeled regions, 155 in held-out DL3DV scenes and 600 in held-out DMS photos, and the DMS regions cover 36 material classes.

\begin{table*}[t]
\centering\footnotesize
\caption{\textbf{Ranges of the material classes.} The ranges come from engineering handbooks~\cite{cued2003databook,engineeringtoolbox} and from the per-part labels of UniPhysGen~\cite{uniphysgen}. Density in kg/m$^3$ and Young's modulus in Pa are given as base-10 logarithms. For classes of objects that can be hollow, the density range runs from the hollow end to the solid material. Src.\ names the source of the density range, U for UniPhysGen and H for handbook ranges. Ranges marked with an asterisk are centered on the handbook reference value of the class with a width of 0.2 in friction or 1 in log stiffness, and friction ranges are clipped below at 0.02, which applies to Ice and Water.}
\label{tab:supp_classranges}
\setlength{\tabcolsep}{3pt}
\resizebox{\textwidth}{!}{%
\begin{tabular}{l cccc @{\hspace{12pt}} l cccc}
\toprule
Class & $\log_{10}\rho$ & $\mu$ & $\log_{10}E$ & Src. & Class & $\log_{10}\rho$ & $\mu$ & $\log_{10}E$ & Src. \\
\midrule
Animal skin & 1.65--3.08 & 0.35--0.65 & 7.70--8.78 & U & Mirror & 2.18--3.40 & 0.30--0.60 & 10.81--10.85 & U \\
Asphalt & 3.34--3.38 & 0.45--0.70 & 9.48--10.86 & H & Paint/plaster/enamel & 2.85--3.11 & 0.30--0.50$^*$ & 8.98--9.98$^*$ & H \\
Bone/teeth/horn & 2.60--3.30 & 0.30--0.50$^*$ & 9.76--10.76$^*$ & H & Paper & 1.43--2.97 & 0.20--0.60 & 9.00--9.60 & U \\
Brickwork & 3.20--3.30 & 0.50--0.70$^*$ & 9.85--10.85$^*$ & H & Person & 2.99--3.04 & 0.40--0.60$^*$ & 4.50--5.50$^*$ & H \\
Cardboard & 1.43--2.95 & 0.20--0.60 & 8.48--9.60 & U & Photograph/painting & 1.43--2.97 & 0.20--0.60 & 9.00--9.60 & U \\
Carpet/rug & 2.18--2.60 & 0.30--0.65 & 5.00--9.70 & H & Plastic, clear & 1.69--3.14 & 0.30--0.55 & 9.00--9.48 & U \\
Ceiling tile & 2.30--2.60 & 0.30--0.50$^*$ & 7.50--8.50$^*$ & H & Plastic, non-clear & 1.69--3.14 & 0.30--0.55 & 9.00--9.48 & U \\
Ceramic & 1.99--3.40 & 0.35--0.60 & 10.48--11.00 & U & Rubber/latex & 1.91--3.08 & 0.60--0.78 & 6.29--7.70 & U \\
Chalkboard/blackboard & 2.85--3.45 & 0.20--0.40$^*$ & 9.58--10.58$^*$ & H & Sand & 3.15--3.28 & 0.50--0.70$^*$ & 7.20--8.20$^*$ & H \\
Concrete & 3.34--3.40 & 0.45--0.66 & 10.30--10.86 & H & Skin/lips & 2.99--3.04 & 0.80--1.00$^*$ & 4.50--5.50$^*$ & H \\
Cork/corkboard & 2.08--2.38 & 0.40--0.60$^*$ & 6.91--7.91$^*$ & H & Snow & 1.70--2.70 & 0.25--0.45$^*$ & 5.50--6.50$^*$ & H \\
Engineered stone & 3.34--3.45 & 0.30--0.66 & 10.08--10.86 & U & Soil/mud & 3.04--3.30 & 0.40--0.60$^*$ & 6.50--7.50$^*$ & H \\
Fabric/cloth & 1.27--3.14 & 0.30--0.65 & 4.70--9.70 & U & Stone, natural & 3.34--3.45 & 0.30--0.66 & 10.08--10.86 & U \\
Foam & 1.30--1.90 & 0.55--0.70 & 4.30--7.78 & U & Stone, polished & 3.34--3.45 & 0.30--0.66 & 10.08--10.86 & U \\
Foliage & 1.75--3.00 & 0.25--0.60 & 6.30--9.95 & H & Tile & 3.34--3.40 & 0.35--0.60 & 10.48--11.00 & U \\
Food & 2.22--3.13 & 0.40--0.62 & 5.00--9.48 & U & Upholstery & 1.30--2.60 & 0.33--0.65 & 4.70--9.70 & H \\
Fur & 1.70--2.48 & 0.30--0.65 & 4.00--9.70 & H & Wallpaper & 2.85--3.11 & 0.10--0.30$^*$ & 8.98--9.98$^*$ & H \\
Gemstone/quartz & 3.42--3.43 & 0.39--0.66 & 10.30--10.86 & H & Water & 3.00--3.00 & 0.02--0.20$^*$ & -- & H \\
Glass & 2.18--3.40 & 0.30--0.60 & 10.81--10.85 & U & Wax & 2.21--2.96 & 0.30--0.60 & 6.48--8.70 & U \\
Hair & 1.70--2.48 & 0.30--0.65 & 4.00--9.70 & H & Whiteboard & 2.30--3.08 & 0.10--0.30$^*$ & 9.20--10.20$^*$ & H \\
Ice & 2.95--2.96 & 0.02--0.15$^*$ & 9.45--10.45$^*$ & H & Wicker & 2.00--2.85 & 0.17--0.37$^*$ & 9.74--10.74$^*$ & H \\
Leather & 1.65--3.08 & 0.35--0.65 & 7.70--8.78 & U & Wood & 1.74--2.88 & 0.38--0.55 & 9.51--10.08 & U \\
Metal & 1.85--3.93 & 0.30--0.55 & 10.84--11.32 & U & Wood, tree & 2.78--3.00 & 0.38--0.55 & 9.51--10.08 & H \\
\bottomrule
\end{tabular}}

\end{table*}

\section{Implementation Details}
\label{sec:supp_impl}
In this section, we give the settings of the two factors and their fusion. We describe the appearance prior and its variance, the kinematic likelihood and posterior inference.

\paragraph{Appearance Prior.}
\looseness=-1 The appearance branch predicts density, friction and stiffness from a single image. Its regression network builds on Qwen3-VL 8B~\cite{qwen3vl} with LoRA~\cite{hu2022lora} adapters of rank 16, alpha 32 and dropout 0.05 on the attention and feed-forward projections of the language model, on the vision blocks and on the vision-language mergers. The SAM~2.1~\cite{sam2} image encoder and mask decoder stay frozen, and only the LoRA adapters and the newly added layers are trained. In total, the regression network has 75.0\,M trainable parameters. Each training item is one frame of a DL3DV clip or one DMS photo at $832\times 480$ pixels with random flips and zoom crops, upsampled two times for the vision encoder and resized to $1024\times 1024$ for the SAM encoder. We train 6{,}000 steps at batch size 32, AdamW~\cite{loshchilov2019adamw} without weight decay, separate learning rates for the new layers, the language and merger adapters and the vision adapters, bf16 and gradient clipping at 1.0. It trains on the 10{,}185 DL3DV scenes and 11{,}784 DMS photos of IPE-Static in \cref{sec:supp_data} plus 55 Open Images photos~\cite{Kuznetsova_2020} of materials that IPE-Static rarely covers, and at test time it reads every frame at the same $832\times 480$ pixels.

\paragraph{Prior Variance.}
The variance of the appearance prior comes from a second network that recognizes the material class. This network has the same architecture as the regression network and is trained under a cross-entropy loss on the 46 material classes of \cref{tab:supp_classranges}, whose ranges, from engineering handbooks~\cite{cued2003databook,engineeringtoolbox} and the per-part labels of UniPhysGen~\cite{uniphysgen}, give the midpoints $m_c$ and variances $\sigma_c^2$ of Eq.~(\ref{eq:classvar}), and a class without a stiffness range takes the full stiffness range of the mapping.

\paragraph{Kinematic Likelihood.}
As mentioned in \cref{sec:impl}, the kinematic branch is fully fine-tuned from the public text-to-video weights of Wan~2.1 1.3B~\cite{wan2025}. The two refinement blocks and the variance head add 95.7\,M parameters to the 1.419\,B of Wan~2.1 1.3B, which gives 1.51\,B in total. The network reads the clean latent of 81 frames at $832\times 480$ pixels at diffusion timestep 0, a grid of $21\times 60\times 104$ latent cells with 16 channels. The prompt names the property. The fixed linear mapping of the training objective takes friction coefficients from 0 to 1.2, base-10 log densities in kg/m$^3$ from 1.0 to 4.5 and base-10 log Young's moduli in Pa from 3.0 to 12.0 to gray levels from 0.1 to 1.0. Values outside these ranges are clipped to their ends. Pixels without a label are set to gray level 0, and the weight $M$ of Eq.~(\ref{eq:lossV}) is 0 on unlabeled latent cells, so they are left out of the loss. Counterfactual mid-training runs 8{,}000 steps with AdamW, betas of 0.9 and 0.95, no weight decay, a peak learning rate of $10^{-5}$ with warmup and cosine decay in each stage, a global batch size of 16 clips, bf16 mixed precision, gradient checkpointing and gradient clipping at 1.0. As in the multi-stage training of video diffusion models~\cite{wan2025}, the 8{,}000 steps form three stages of 4{,}000, 2{,}000 and 2{,}000 steps. Each stage restarts the optimizer. The redrawn labels of \cref{sec:likelihood} are drawn uniformly over the property range, with one value for each object in each clip. On the latent cells of the varied object, $M$ equals $U(y)/p(y)$ for the label $y$ of the varied object, where $p$ is a 30-bin histogram of the varied-object labels over the training clips and $U$ is uniform over the property range. $M$ is then clipped between 0.2 and 5 and normalized to a mean of 1.

\paragraph{Posterior Inference.}
As in Sec.~\ref{sec:fusion}, we multiply the appearance prior and the kinematic likelihood in each latent cell and channel. Both prior networks read each of the 81 frames of a clip independently. The small fixed floor added to the latent prior variance is $10^{-3}$ per channel, and apart from this floor, the variances receive no dataset-specific offset or scaling.

\section{Evaluation Protocol}
\label{sec:supp_eval}
In this section, we define how the values of the main tables are computed. We describe the metrics, the test sets, the baselines with their prompts, the confidence intervals and the Wilcoxon signed-rank test~\cite{wilcoxon1945}.

\paragraph{Metrics.}
The metrics test how well a method orders objects by each property and how close its values come to the ground truth. Each metric follows prior work. Pearson $r$ is used by Physics~101~\cite{wu2016physics} and IDPP~\cite{idpp}, ALDE by NeRF2Physics~\cite{nerf2physics} and PhysGS~\cite{physgs}, Rel AUC follows the ROC AUC~\cite{fawcett2006roc} of IDPP for relative comparisons, and pair accuracy follows the pairwise relationship accuracy of NeRF2Physics. For \method, we decode the posterior mean with the frozen VAE, convert it to physical units and take the median over all mask pixels of all decoded frames in which the object is visible. As in \cref{sec:setup}, Pearson $r$ and ALDE are computed in log space, and ALDE is the mean absolute difference of base-10 logarithms. Pair accuracy is the fraction of clip pairs with different ground truth that a method orders correctly, with half credit for ties. On IDPP, Rel AUC is the area under the ROC curve for judging which of two objects has the higher friction coefficient, over pairs of IDPP objects with different measured friction, each counted in both orders. Each of the 14 axes of the radar in Fig.~\ref{fig:teaser} shows one of these ranking metrics, namely Pearson $r$ on Physics~101, IPE-Real, DL3DV and DMS, Rel AUC on IDPP and pair accuracy on IPE-Sim. Each axis is normalized by its largest plotted value.

\paragraph{Test Sets.}
\looseness=-1 We evaluate on simulated clips, public real videos, our real recordings and static images. Pair accuracy on IPE-Sim compares two clips of the same counterfactual group and camera. On Physics~101~\cite{wu2016physics}, we score its 362 ramp collision clips from 181 trials, with densities from 55 to 10{,}584\,kg/m$^3$. Density shows in the collision, since the slide down the ramp before contact does not depend on mass. On IDPP~\cite{idpp}, we score 68 clips of five objects with friction coefficients from 0.105 to 0.544. On IPE-Real, pairing every two collision clips with different loads and every two sliding clips with different pads gives 5{,}500 and 3{,}600 pairs of clips that look the same. Squeeze adds 316 pairs of different foams in the same position group and from the same camera. The static test set has 155 labeled regions in held-out DL3DV scenes and 600 in held-out DMS photos.

\begin{figure*}[t]
\input{sec/supp/tab_supp_prompts}
\vspace{-6pt}
\caption{\textbf{Prompts of the vision-language models.} One prompt per property. \texttt{<object>} names the queried object, or the region outlined in red in static scenes, and for a single photo the first sentence reads ``This photo shows a real scene.''}
\label{fig:supp_prompts}
\end{figure*}

\paragraph{Baselines.}
Following the protocol of \cref{sec:setup}, each vision-language model receives 8 evenly spaced frames of each clip at a width of 768 pixels, or the DMS photo, with static regions outlined in red, and a prompt that names the object and the property. \cref{fig:supp_frames} reports other frame counts. Open models decode greedily in bf16, and GPT-6 Astra~\cite{astra} runs with reasoning effort low. \cref{tab:supp_effort} reports medium and high effort. We parse the JSON block of each answer. NeRF2Physics~\cite{nerf2physics} runs on each frame with Qwen3-VL 8B as its language model, and its Shore hardness is converted to Young's modulus with the relations of Gent~\cite{gent1958hardness} for Shore A and Qi \etal~\cite{qi2003durometer} for Shore D. PhysGS~\cite{physgs} runs on a single view with the object masks and Qwen3-VL 8B. The IDPP row uses the released V-JEPA~2~\cite{vjepa2} friction head of IDPP. \cref{fig:supp_prompts} lists the prompts of the vision-language models. Inclined-plane measurement with $\mu=\tan\theta$ is also used for friction ground truth in prior vision work~\cite{zhang2016friction}, and static and kinetic coefficients order material pairs almost identically, with a Spearman correlation of 0.96 over the 13 pairs tabulated in~\cite{openstax2016}. For the dense maps of \cref{sec:supp_qual}, NeRF2Physics evaluates 56-pixel patches with a stride of 12 pixels, and PhysGS queries up to 40 regions of an automatic SAM~2.1 segmentation that each cover at least 0.5\% of the frame.

\begin{table*}[t]
\caption{\textbf{Confidence intervals on simulated videos.} \looseness=-1 Each main table value with its 95\% confidence interval from 2{,}000 bootstrap resamples and the percentile method, shown in gray as [lower, upper] after each value. IPE-Sim resamples the counterfactual groups.}
\label{tab:ci_sim}
\vspace{-0.6em}
\centering
\footnotesize
\setlength{\tabcolsep}{1pt}
\renewcommand{\arraystretch}{1.0}
\resizebox{\textwidth}{!}{%
\begin{tabular}{l cccccc}
\toprule
Method & \multicolumn{3}{c}{Density $\rho$} & \multicolumn{3}{c}{Friction coefficient $\mu$} \\
\cmidrule(lr){2-4}\cmidrule(l){5-7}
 & Pearson $r\!\uparrow$ & ALDE$\downarrow$ & Pair acc.$\uparrow$ & Pearson $r\!\uparrow$ & ALDE$\downarrow$ & Pair acc.$\uparrow$ \\
\midrule
NeRF2Physics~\cite{nerf2physics} & 0.249~\ci{0.064, 0.400} & 0.672~\ci{0.551, 0.802} & 0.477~\ci{0.426, 0.528} & 0.156~\ci{$-$0.024, 0.332} & 0.289~\ci{0.253, 0.326} & 0.643~\ci{0.435, 0.842} \\
PhysGS~\cite{physgs} & -- & -- & -- & $-$0.090~\ci{$-$0.251, 0.088} & 0.317~\ci{0.271, 0.361} & 0.500~\ci{0.382, 0.619} \\
IDPP~\cite{idpp} & -- & -- & -- & 0.614~\ci{0.493, 0.700} & 0.445~\ci{0.393, 0.494} & 0.857~\ci{0.684, 1.000} \\
Qwen3-VL 8B~\cite{qwen3vl} & 0.224~\ci{0.052, 0.373} & 0.576~\ci{0.488, 0.673} & 0.518~\ci{0.495, 0.540} & $-$0.076~\ci{$-$0.288, 0.138} & 0.943~\ci{0.779, 1.120} & 0.333~\ci{0.211, 0.455} \\
Qwen3-VL 32B~\cite{qwen3vl} & 0.145~\ci{$-$0.060, 0.335} & 0.614~\ci{0.512, 0.729} & 0.508~\ci{0.477, 0.540} & $-$0.074~\ci{$-$0.198, 0.063} & 1.728~\ci{1.526, 1.926} & 0.333~\ci{0.225, 0.433} \\
Cosmos-Reason2 32B~\cite{cosmosreason1} & 0.016~\ci{$-$0.108, 0.129} & 3.148~\ci{2.950, 3.334} & 0.497~\ci{0.471, 0.523} & 0.103~\ci{$-$0.115, 0.300} & 1.198~\ci{1.039, 1.361} & 0.429~\ci{0.286, 0.571} \\
InternVL3.5 8B~\cite{internvl35} & 0.269~\ci{0.102, 0.425} & 0.583~\ci{0.502, 0.674} & 0.463~\ci{0.414, 0.512} & 0.042~\ci{$-$0.109, 0.198} & 0.286~\ci{0.252, 0.322} & 0.556~\ci{0.369, 0.727} \\
GPT-6 Astra~\cite{astra} & 0.689~\ci{0.578, 0.778} & 0.391~\ci{0.332, 0.452} & 0.518~\ci{0.477, 0.562} & 0.761~\ci{0.679, 0.831} & 0.198~\ci{0.173, 0.225} & 0.929~\ci{0.842, 1.000} \\
\midrule
\method & 0.871~\ci{0.824, 0.905} & 0.268~\ci{0.232, 0.311} & 0.720~\ci{0.672, 0.768} & 0.785~\ci{0.712, 0.843} & 0.208~\ci{0.185, 0.233} & 1.000~\ci{1.000, 1.000} \\
\bottomrule
\end{tabular}}
\vspace{0.3em}
\begin{tabular*}{\textwidth}{@{\extracolsep{\fill}}l ccc}
\toprule
Method & \multicolumn{3}{c}{Stiffness $E$} \\
\cmidrule(l){2-4}
 & Pearson $r\!\uparrow$ & ALDE$\downarrow$ & Pair acc.$\uparrow$ \\
\midrule
NeRF2Physics~\cite{nerf2physics} & 0.132~\ci{$-$0.008, 0.261} & 1.664~\ci{1.542, 1.783} & 0.483~\ci{0.426, 0.542} \\
PhysGS~\cite{physgs} & 0.203~\ci{0.079, 0.317} & 5.135~\ci{4.973, 5.298} & 0.509~\ci{0.468, 0.548} \\
IDPP~\cite{idpp} & -- & -- & -- \\
Qwen3-VL 8B~\cite{qwen3vl} & 0.021~\ci{$-$0.130, 0.258} & 1.703~\ci{1.402, 2.068} & 0.478~\ci{0.455, 0.500} \\
Qwen3-VL 32B~\cite{qwen3vl} & 0.202~\ci{0.072, 0.335} & 1.061~\ci{0.946, 1.174} & 0.506~\ci{0.486, 0.525} \\
Cosmos-Reason2 32B~\cite{cosmosreason1} & 0.276~\ci{0.109, 0.472} & 3.067~\ci{2.780, 3.353} & 0.519~\ci{0.492, 0.549} \\
InternVL3.5 8B~\cite{internvl35} & 0.010~\ci{$-$0.100, 0.129} & 1.142~\ci{0.995, 1.295} & 0.487~\ci{0.445, 0.531} \\
GPT-6 Astra~\cite{astra} & 0.470~\ci{0.387, 0.569} & 0.902~\ci{0.769, 1.038} & 0.651~\ci{0.607, 0.693} \\
\midrule
\method & 0.763~\ci{0.700, 0.818} & 0.404~\ci{0.367, 0.445} & 0.897~\ci{0.853, 0.933} \\
\bottomrule
\end{tabular*}
\end{table*}

\begin{table*}[t]
\caption{\textbf{Confidence intervals on real videos.} Each main table value with its 95\% confidence interval from 2{,}000 bootstrap resamples and the percentile method, shown in gray as [lower, upper] after each value. Physics 101 resamples trials with both cameras together, IPE-Real density mass levels, IPE-Real friction pads, IPE-Real stiffness position groups and IDPP objects.}
\label{tab:ci_real}
\vspace{-0.6em}
\centering
\footnotesize
\setlength{\tabcolsep}{1pt}
\renewcommand{\arraystretch}{1.0}
\begin{tabular*}{\textwidth}{@{\extracolsep{\fill}}l cccc}
\toprule
Method & \multicolumn{4}{c}{Density $\rho$} \\
\cmidrule(l){2-5}
 & \multicolumn{2}{c}{Physics 101} & \multicolumn{2}{c}{IPE-Real} \\
\cmidrule(lr){2-3}\cmidrule(l){4-5}
 & Pearson $r\!\uparrow$ & ALDE$\downarrow$ & Pearson $r\!\uparrow$ & ALDE$\downarrow$ \\
\midrule
NeRF2Physics~\cite{nerf2physics} & 0.093~\ci{$-$0.049, 0.225} & 0.528~\ci{0.470, 0.589} & 0.209~\ci{$-$0.041, 0.406} & 0.585~\ci{0.414, 0.778} \\
Qwen3-VL 8B~\cite{qwen3vl} & 0.424~\ci{0.315, 0.517} & 0.313~\ci{0.275, 0.352} & $-$0.029~\ci{$-$0.209, 0.207} & 0.872~\ci{0.648, 1.136} \\
Qwen3-VL 32B~\cite{qwen3vl} & $-$0.082~\ci{$-$0.192, 0.040} & 0.627~\ci{0.530, 0.729} & 0.122~\ci{$-$0.041, 0.284} & 0.878~\ci{0.661, 1.132} \\
Cosmos-Reason2 32B~\cite{cosmosreason1} & 0.300~\ci{0.188, 0.393} & 1.743~\ci{1.581, 1.903} & 0.139~\ci{$-$0.075, 0.296} & 0.892~\ci{0.656, 1.115} \\
InternVL3.5 8B~\cite{internvl35} & 0.130~\ci{0.019, 0.245} & 0.409~\ci{0.359, 0.464} & $-$0.065~\ci{$-$0.252, 0.062} & 0.442~\ci{0.325, 0.559} \\
GPT-6 Astra~\cite{astra} & 0.526~\ci{0.384, 0.636} & 0.307~\ci{0.271, 0.341} & 0.403~\ci{0.153, 0.527} & 0.436~\ci{0.276, 0.617} \\
\midrule
\method & 0.808~\ci{0.731, 0.861} & 0.228~\ci{0.200, 0.257} & 0.884~\ci{0.688, 0.940} & 0.249~\ci{0.157, 0.355} \\
\bottomrule
\end{tabular*}
\vspace{0.3em}
\resizebox{\textwidth}{!}{%
\begin{tabular}{l cccc cc}
\toprule
Method & \multicolumn{4}{c}{Friction coefficient $\mu$} & \multicolumn{2}{c}{Stiffness $E$} \\
\cmidrule(lr){2-5}\cmidrule(l){6-7}
 & \multicolumn{2}{c}{IDPP} & \multicolumn{2}{c}{IPE-Real} & \multicolumn{2}{c}{IPE-Real} \\
\cmidrule(lr){2-3}\cmidrule(lr){4-5}\cmidrule(l){6-7}
 & Rel AUC$\uparrow$ & ALDE$\downarrow$ & Pearson $r\!\uparrow$ & ALDE$\downarrow$ & Pearson $r\!\uparrow$ & ALDE$\downarrow$ \\
\midrule
NeRF2Physics~\cite{nerf2physics} & 0.614~\ci{0.269, 0.828} & 0.289~\ci{0.211, 0.359} & $-$0.173~\ci{$-$0.302, $-$0.028} & 0.159~\ci{0.095, 0.238} & 0.426~\ci{0.340, 0.514} & 1.921~\ci{1.854, 2.016} \\
PhysGS~\cite{physgs} & 0.589~\ci{0.450, 0.884} & 0.331~\ci{0.241, 0.400} & $-$0.019~\ci{$-$0.223, 0.117} & 0.163~\ci{0.090, 0.250} & 0.143~\ci{$-$0.006, 0.266} & 3.605~\ci{3.445, 3.803} \\
IDPP~\cite{idpp} & 0.585~\ci{0.350, 0.831} & 0.563~\ci{0.446, 0.743} & 0.423~\ci{$-$0.279, 0.781} & 0.221~\ci{0.148, 0.297} & -- & -- \\
Qwen3-VL 8B~\cite{qwen3vl} & 0.462~\ci{0.286, 0.580} & 0.683~\ci{0.470, 0.917} & $-$0.323~\ci{$-$0.649, 0.241} & 0.174~\ci{0.110, 0.243} & 0.125~\ci{$-$0.002, 0.222} & 0.554~\ci{0.521, 0.602} \\
Qwen3-VL 32B~\cite{qwen3vl} & 0.516~\ci{0.435, 0.634} & 2.040~\ci{1.743, 2.343} & 0.146~\ci{$-$0.085, 0.286} & 0.266~\ci{0.199, 0.336} & 0.086~\ci{0.013, 0.177} & 0.610~\ci{0.566, 0.671} \\
Cosmos-Reason2 32B~\cite{cosmosreason1} & 0.515~\ci{0.390, 0.715} & 0.385~\ci{0.264, 0.568} & $-$0.095~\ci{$-$0.297, 0.212} & 0.357~\ci{0.259, 0.453} & 0.315~\ci{0.254, 0.393} & 0.888~\ci{0.804, 0.976} \\
InternVL3.5 8B~\cite{internvl35} & 0.638~\ci{0.533, 0.695} & 0.210~\ci{0.149, 0.290} & $-$0.040~\ci{$-$0.211, 0.134} & 0.173~\ci{0.127, 0.223} & 0.213~\ci{0.067, 0.325} & 0.674~\ci{0.595, 0.772} \\
GPT-6 Astra~\cite{astra} & 0.780~\ci{0.622, 0.930} & 0.284~\ci{0.210, 0.334} & 0.450~\ci{$-$0.163, 0.864} & 0.131~\ci{0.095, 0.174} & 0.533~\ci{0.435, 0.655} & 0.505~\ci{0.473, 0.540} \\
\midrule
\method & 0.913~\ci{0.766, 0.975} & 0.186~\ci{0.106, 0.286} & 0.599~\ci{$-$0.081, 0.935} & 0.154~\ci{0.094, 0.225} & 0.645~\ci{0.556, 0.762} & 0.307~\ci{0.282, 0.340} \\
\bottomrule
\end{tabular}}
\end{table*}

\begin{table*}[t]
\caption{\textbf{Confidence intervals on static images.} Each main table value with its 95\% confidence interval from 2{,}000 bootstrap resamples and the percentile method, shown in gray as [lower, upper] after each value. DL3DV resamples scenes and DMS resamples photos.}
\label{tab:ci_static}
\vspace{-0.6em}
\centering
\footnotesize
\setlength{\tabcolsep}{1pt}
\renewcommand{\arraystretch}{1.0}
\begin{tabular*}{\textwidth}{@{\extracolsep{\fill}}l cccc}
\toprule
Method & \multicolumn{4}{c}{Density $\rho$} \\
\cmidrule(l){2-5}
 & \multicolumn{2}{c}{DL3DV} & \multicolumn{2}{c}{DMS} \\
\cmidrule(lr){2-3}\cmidrule(l){4-5}
 & Pearson $r\!\uparrow$ & ALDE$\downarrow$ & Pearson $r\!\uparrow$ & ALDE$\downarrow$ \\
\midrule
NeRF2Physics~\cite{nerf2physics} & 0.124~\ci{0.007, 0.236} & 0.403~\ci{0.357, 0.449} & 0.209~\ci{0.143, 0.282} & 0.551~\ci{0.520, 0.584} \\
PhysGS~\cite{physgs} & -- & -- & -- & -- \\
IDPP~\cite{idpp} & -- & -- & -- & -- \\
Qwen3-VL 8B~\cite{qwen3vl} & 0.202~\ci{0.070, 0.286} & 1.058~\ci{0.659, 1.448} & 0.152~\ci{0.048, 0.246} & 1.000~\ci{0.763, 1.242} \\
Qwen3-VL 32B~\cite{qwen3vl} & 0.190~\ci{0.010, 0.331} & 2.078~\ci{1.565, 2.451} & 0.066~\ci{$-$0.046, 0.170} & 1.883~\ci{1.651, 2.091} \\
Cosmos-Reason2 32B~\cite{cosmosreason1} & 0.230~\ci{0.092, 0.351} & 2.395~\ci{1.999, 2.720} & 0.101~\ci{0.001, 0.192} & 2.189~\ci{1.987, 2.387} \\
InternVL3.5 8B~\cite{internvl35} & 0.268~\ci{0.142, 0.413} & 0.422~\ci{0.303, 0.574} & 0.122~\ci{0.051, 0.201} & 0.416~\ci{0.382, 0.451} \\
GPT-6 Astra~\cite{astra} & 0.628~\ci{0.489, 0.724} & 0.300~\ci{0.234, 0.363} & 0.387~\ci{0.317, 0.453} & 0.425~\ci{0.391, 0.459} \\
\midrule
\method & 0.703~\ci{0.612, 0.767} & 0.243~\ci{0.211, 0.269} & 0.655~\ci{0.601, 0.705} & 0.263~\ci{0.247, 0.278} \\
\bottomrule
\end{tabular*}
\vspace{0.3em}
\begin{tabular*}{\textwidth}{@{\extracolsep{\fill}}l cccc}
\toprule
Method & \multicolumn{4}{c}{Friction coefficient $\mu$} \\
\cmidrule(l){2-5}
 & \multicolumn{2}{c}{DL3DV} & \multicolumn{2}{c}{DMS} \\
\cmidrule(lr){2-3}\cmidrule(l){4-5}
 & Pearson $r\!\uparrow$ & ALDE$\downarrow$ & Pearson $r\!\uparrow$ & ALDE$\downarrow$ \\
\midrule
NeRF2Physics~\cite{nerf2physics} & $-$0.110~\ci{$-$0.297, 0.097} & 0.176~\ci{0.154, 0.205} & $-$0.001~\ci{$-$0.088, 0.086} & 0.139~\ci{0.131, 0.147} \\
PhysGS~\cite{physgs} & 0.280~\ci{0.096, 0.423} & 0.145~\ci{0.128, 0.164} & 0.031~\ci{$-$0.031, 0.093} & 0.149~\ci{0.097, 0.226} \\
IDPP~\cite{idpp} & $-$0.052~\ci{$-$0.206, 0.066} & 0.562~\ci{0.503, 0.626} & $-$0.031~\ci{$-$0.093, 0.042} & 0.782~\ci{0.749, 0.820} \\
Qwen3-VL 8B~\cite{qwen3vl} & 0.100~\ci{$-$0.193, 0.231} & 0.187~\ci{0.141, 0.274} & 0.040~\ci{$-$0.028, 0.125} & 0.226~\ci{0.109, 0.384} \\
Qwen3-VL 32B~\cite{qwen3vl} & 0.090~\ci{$-$0.024, 0.215} & 0.285~\ci{0.192, 0.415} & 0.084~\ci{0.032, 0.149} & 0.183~\ci{0.119, 0.288} \\
Cosmos-Reason2 32B~\cite{cosmosreason1} & 0.133~\ci{0.007, 0.234} & 0.203~\ci{0.165, 0.259} & $-$0.065~\ci{$-$0.147, 0.004} & 0.295~\ci{0.228, 0.392} \\
InternVL3.5 8B~\cite{internvl35} & 0.061~\ci{$-$0.074, 0.170} & 0.217~\ci{0.191, 0.240} & 0.021~\ci{$-$0.054, 0.103} & 0.160~\ci{0.137, 0.195} \\
GPT-6 Astra~\cite{astra} & 0.272~\ci{0.114, 0.429} & 0.153~\ci{0.128, 0.184} & 0.245~\ci{0.170, 0.322} & 0.135~\ci{0.125, 0.145} \\
\midrule
\method & 0.769~\ci{0.688, 0.847} & 0.081~\ci{0.064, 0.097} & 0.588~\ci{0.517, 0.646} & 0.066~\ci{0.061, 0.071} \\
\bottomrule
\end{tabular*}
\vspace{0.3em}
\begin{tabular*}{\textwidth}{@{\extracolsep{\fill}}l cccc}
\toprule
Method & \multicolumn{4}{c}{Stiffness $E$} \\
\cmidrule(l){2-5}
 & \multicolumn{2}{c}{DL3DV} & \multicolumn{2}{c}{DMS} \\
\cmidrule(lr){2-3}\cmidrule(l){4-5}
 & Pearson $r\!\uparrow$ & ALDE$\downarrow$ & Pearson $r\!\uparrow$ & ALDE$\downarrow$ \\
\midrule
NeRF2Physics~\cite{nerf2physics} & 0.105~\ci{$-$0.064, 0.260} & 2.760~\ci{2.680, 2.862} & 0.205~\ci{0.125, 0.278} & 2.549~\ci{2.456, 2.644} \\
PhysGS~\cite{physgs} & 0.165~\ci{$-$0.008, 0.372} & 1.548~\ci{1.241, 1.858} & 0.173~\ci{0.086, 0.261} & 1.471~\ci{1.374, 1.563} \\
Qwen3-VL 8B~\cite{qwen3vl} & 0.240~\ci{0.134, 0.329} & 1.631~\ci{1.332, 1.902} & 0.114~\ci{0.060, 0.184} & 1.471~\ci{1.369, 1.578} \\
Qwen3-VL 32B~\cite{qwen3vl} & 0.434~\ci{0.204, 0.554} & 1.393~\ci{1.203, 1.556} & 0.175~\ci{0.100, 0.264} & 1.463~\ci{1.343, 1.582} \\
Cosmos-Reason2 32B~\cite{cosmosreason1} & 0.267~\ci{0.020, 0.478} & 1.849~\ci{1.481, 2.229} & 0.033~\ci{$-$0.020, 0.097} & 1.520~\ci{1.393, 1.645} \\
InternVL3.5 8B~\cite{internvl35} & 0.331~\ci{0.006, 0.488} & 1.842~\ci{1.485, 2.232} & 0.242~\ci{0.158, 0.326} & 1.440~\ci{1.341, 1.539} \\
GPT-6 Astra~\cite{astra} & 0.573~\ci{0.363, 0.716} & 1.045~\ci{0.871, 1.214} & 0.565~\ci{0.492, 0.636} & 1.099~\ci{0.992, 1.210} \\
\midrule
\method & 0.728~\ci{0.604, 0.803} & 1.611~\ci{1.533, 1.685} & 0.755~\ci{0.718, 0.786} & 1.004~\ci{0.921, 1.090} \\
\bottomrule
\end{tabular*}
\end{table*}

\paragraph{Statistical Significance.}
\method scores higher than GPT-6 Astra on all 14 dataset and property pairs, with $p = 1.2\times10^{-4}$ in the exact two-sided Wilcoxon signed-rank test~\cite{wilcoxon1945}, which Dem{\v{s}}ar~\cite{demsar2006} recommends for comparing two methods over several data sets. The test runs on the difference of Pearson $r$, and on IDPP on the difference of Rel AUC. To count each data source once, we repeat the test after merging the pairs that share it. GPT-6 Astra stays below \method on all 8 independent data sources, counting the three IPE-Real setups separately, at $p = 0.0078$, and on all 6 datasets with the properties averaged within each, at $p = 0.031$. These two values are the smallest $p$-values that an exact test allows for 8 and 6 units. The lead of \method by Pearson $r$ or Rel AUC thus holds under each grouping. \cref{tab:ci_sim,tab:ci_real,tab:ci_static} give the 95\% bootstrap interval~\cite{efron1992bootstrap} of every value of the simulated, real-video and static tables of \cref{sec:comparison}, computed with the percentile method from 2{,}000 resamples of the independent unit of each benchmark. The unit is the counterfactual group on IPE-Sim, the trial on Physics~101, the mass level, pad or position group on IPE-Real, the object on IDPP and the scene or photo on DL3DV and DMS. In the density columns of IPE-Sim, Physics~101 and IPE-Real collision, the interval of Pearson $r$ of \method lies wholly above that of every baseline, so the density lead of \method holds across resampled test units. For the ablation in Tab.~\ref{tab:ablation}, a paired bootstrap with 2{,}000 resamples places Bayesian fusion above both branches in the IPE-Real density and stiffness columns. On IPE-Real density, fusion exceeds the appearance prior by 0.195 in pair accuracy, with a 95\% interval from 0.128 to 0.265, and the kinematic likelihood by 0.028, with an interval from 0.005 to 0.051. On IPE-Real stiffness, the margins are 0.219, from 0.148 to 0.293, and 0.041, from 0.007 to 0.075.

\begin{figure*}[t]
\centering
\includegraphics[width=\textwidth]{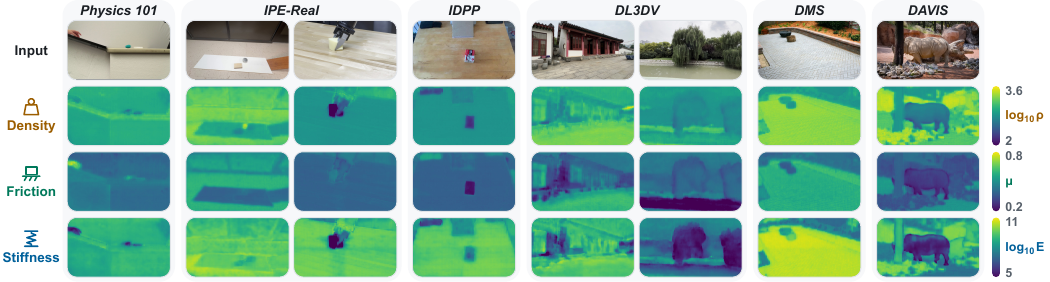}
\caption{\textbf{More property maps.} Density, friction and stiffness maps of \method on real benchmark videos, DL3DV scenes, a DMS photo and a DAVIS~\cite{davis2017} video, with the color scales of \cref{fig:qual}. Each video column shows one frame of the clip.}
\label{fig:supp_maps}
\end{figure*}

\begin{figure*}[t]
\centering
\includegraphics[width=\textwidth]{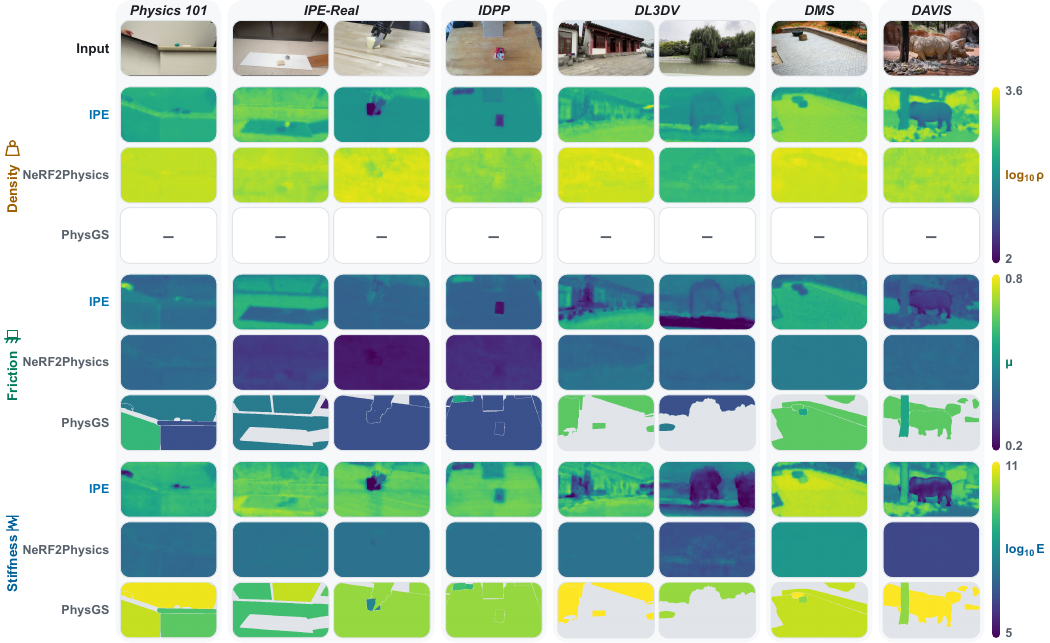}
\caption{\textbf{Comparison with NeRF2Physics and PhysGS.} Density, friction and stiffness maps of \method, NeRF2Physics and PhysGS on the scenes of \cref{fig:supp_maps} with shared color scales. A dash marks the missing PhysGS density, and gray marks pixels outside all PhysGS regions.}
\label{fig:supp_blmaps}
\end{figure*}

\section{Qualitative Results}
\label{sec:supp_qual}
In this section, we present more property maps of \method and compare them with the dense maps of NeRF2Physics and PhysGS. The main tables score one value per object or region, so the maps show what these values come from across the whole frame.

\paragraph{More Property Maps.}
\cref{fig:supp_maps} shows density, friction and stiffness maps of \method on eight clips and photos, with the settings and color scales of Fig.~\ref{fig:qual}. They cover the three real-video benchmarks, two DL3DV scenes, a DMS photo and a DAVIS~\cite{davis2017} video, so one model with unchanged settings reads moving objects, static scenes and single photos. In the IPE-Real squeeze clip, the foam block forms its own region in the density and stiffness maps. In the DL3DV scenes, the DMS photo and the DAVIS video, property boundaries follow object outlines in the input, and the animal in the DAVIS video reads softer than the ground around it. Read inside each object or region mask, maps like these give the values that the main tables score.

\paragraph{Comparison with Dense Baselines.}
NeRF2Physics and PhysGS are the two baselines of the main tables that also output dense maps, so we render their maps on the same scenes with the same color scales in \cref{fig:supp_blmaps}. NeRF2Physics gives a nearly uniform value over most of each frame. Our single-view port of PhysGS uses its single-view prompt, which predicts friction and stiffness, so it gives no density, as in the main tables. It assigns one value to each segmented region and leaves the pixels outside its regions empty. \method separates the objects within each frame in all three properties, in line with its higher Pearson $r$ and Rel AUC than both methods in the main tables.

\section{Additional Experiments}
\label{sec:supp_results}
In this section, we test whether the advantage of \method holds at higher reasoning effort of GPT-6 Astra and with more input frames for Qwen3-VL 8B, and which parts of \method produce it. We first run GPT-6 Astra at medium and high reasoning effort and analyze its stated reasons, then evaluate Qwen3-VL 8B with more input frames, compare with a readout head on frozen video features, ablate counterfactual mid-training and analyze Bayesian fusion.

\begin{figure*}[t]
\centering
\includegraphics[width=0.82\textwidth]{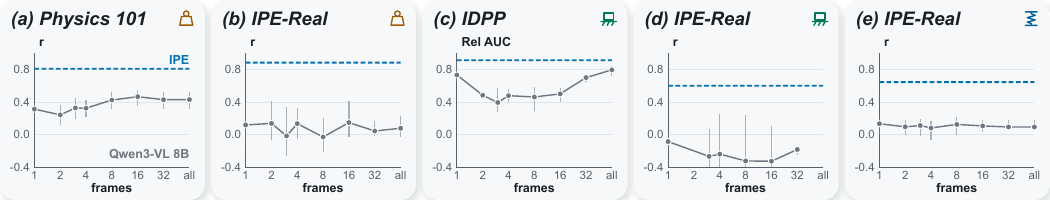}
\caption{\textbf{Number of input frames for Qwen3-VL 8B.} Main metric, Pearson $r$ or Rel AUC on IDPP, on the five real-video benchmarks with 95\% confidence intervals. Panels b, d and e show IPE-Real collision, sliding and squeeze. The dashed line marks \method. Points at 8 frames are from the main results. Sliding has no point at 2 frames and at all frames, where Qwen3-VL 8B gives every clip the same answer, so Pearson $r$ is undefined.}
\label{fig:supp_frames}
\vspace{-4pt}
\end{figure*}

\begin{table*}[t]
\caption{\textbf{GPT-6 Astra at three reasoning efforts.} Scores on the real-video benchmarks of \cref{tab:real} with the same prompts and frames at the top, and the median tokens and seconds per call at the bottom. Low effort is the setting of the main tables, and its seconds per call are measured on 20 clips.}
\label{tab:supp_effort}
\vspace{-0.6em}
\centering
\footnotesize
\setlength{\tabcolsep}{1.5pt}
\renewcommand{\arraystretch}{1.24}
\begin{tabular*}{\textwidth}{@{\extracolsep{\fill}}l c c c c c c c c c c}
\toprule
Method & \multicolumn{4}{c}{Density $\rho$} & \multicolumn{4}{c}{Friction coefficient $\mu$} & \multicolumn{2}{c}{Stiffness $E$} \\
\cmidrule(lr){2-5}\cmidrule(lr){6-9}\cmidrule(l){10-11}
 & \multicolumn{2}{c}{Physics 101} & \multicolumn{2}{c}{IPE-Real} & \multicolumn{2}{c}{IDPP} & \multicolumn{2}{c}{IPE-Real} & \multicolumn{2}{c}{IPE-Real} \\
\cmidrule(lr){2-3}\cmidrule(lr){4-5}\cmidrule(lr){6-7}\cmidrule(lr){8-9}\cmidrule(l){10-11}
 & Pearson $r\!\uparrow$ & ALDE$\downarrow$ & Pearson $r\!\uparrow$ & ALDE$\downarrow$ & Rel AUC$\uparrow$ & ALDE$\downarrow$ & Pearson $r\!\uparrow$ & ALDE$\downarrow$ & Pearson $r\!\uparrow$ & ALDE$\downarrow$ \\
\midrule
GPT-6 Astra, low & 0.526 & 0.307 & 0.403 & 0.436 & 0.780 & 0.284 & 0.450 & 0.131 & 0.533 & 0.505 \\
GPT-6 Astra, medium & 0.511 & 0.313 & 0.573 & 0.396 & 0.767 & 0.280 & 0.481 & 0.124 & 0.492 & 0.503 \\
GPT-6 Astra, high & 0.534 & 0.307 & 0.494 & 0.345 & 0.765 & 0.271 & 0.433 & 0.116 & 0.468 & 0.548 \\
\midrule
\method & 0.808 & 0.228 & 0.884 & 0.249 & 0.913 & 0.186 & 0.599 & 0.154 & 0.645 & 0.307 \\
\bottomrule
\end{tabular*}
\par\vspace{0.4em}
\begin{tabular*}{\textwidth}{@{\extracolsep{\fill}}l c c c c@{}}
\toprule
Reasoning effort & Prompt tokens & Completion tokens & Reasoning tokens & Seconds per call \\
\midrule
Low & 3,333 & 94 & 27 & 4.9 \\
Medium & 3,333 & 189 & 125 & 7.0 \\
High & 3,333 & 713 & 643 & 18.8 \\
\bottomrule
\end{tabular*}
\vspace{-0.8em}
\end{table*}

\paragraph{Effect of Reasoning Effort.}
\label{sec:supp_effort}
If the gap to \method came from too little reasoning, more reasoning should narrow it. We rerun GPT-6 Astra at medium and high reasoning effort on the five real-video benchmarks, with the prompts and frames of \cref{sec:supp_eval}. The median completion grows from 94 tokens at low effort to 189 and 713 tokens at medium and high effort, yet its Pearson $r$ or Rel AUC stays at least 0.11 below that of \method on all five benchmarks, as \cref{tab:supp_effort} shows. The stated reasons suggest why. For each answer on the two density benchmarks, Physics~101 and IPE-Real collision, we label the one-sentence reason of GPT-6 Astra as naming a material or describing motion by matching a fixed list of material and motion words. At every effort, 88 to 100\% of the reasons name a material and at most 5\% describe motion, as in ``The sliding object appears to be a solid painted wooden toy cube, for which a bulk density of about 0.6\,g/cm$^3$ is typical.'' The stated reasons of GPT-6 Astra thus cite the recognized material and not the observed motion, while \method reads the properties from the observed motion.

\paragraph{Effect of the Number of Input Frames.}
\label{sec:supp_frames}
If a vision-language model lacked only the frames that show the motion, more input frames should close its gap. We give Qwen3-VL 8B 1, 2, 3, 4, 8, 16 or 32 frames, sampled uniformly as its 8 frames in \cref{sec:setup}, or all frames that the 8 frames are sampled from, and change the frame count in the prompt. As \cref{fig:supp_frames} shows, Pearson $r$ on Physics~101 is 0.24 to 0.33 with 1 to 4 frames and levels off at 0.42 to 0.47 with 8 or more frames, against 0.808 for \method. On IDPP, Rel AUC stays below the 0.913 of \method at every frame count. On IPE-Real, Pearson $r$ stays between $-0.33$ and 0.15 at every frame count where it is defined. More frames thus give the vision-language model more of the motion but do not reach \method. With the larger Qwen3-VL 32B at 1, 4, 8, 16 and 32 frames, Pearson $r$ on Physics~101 stays between $-0.11$ and $-0.02$, while \method reads density from the collision.

\paragraph{Comparison with a Frozen-Feature Readout.}
\label{sec:supp_readout}
This comparison tests whether a light head on the frozen features of the pretrained video model would suffice. We train a readout head on the simulated clips while Wan~2.1 1.3B stays frozen. It has four learned queries, two cross-attention layers and an MLP, and it reads 210 pooled tokens from blocks 10, 20 and 30 at timestep 0, with one head per property and an L1 loss. The learning rate and the number of epochs are selected on 5\% of the training groups held out for validation. On Physics~101, the kinematic branch alone reaches a Pearson $r$ of 0.800 against 0.138 for the readout head, and on IDPP a Rel AUC of 0.899 against 0.693. Unlike the readout head, the fine-tuned branch keeps the full grid of latent cells and adapts every layer. Fine-tuning all weights thus carries the simulated supervision of \method over to real videos far better than a readout head on the frozen video features.

\begin{table}[t]
\caption{\textbf{Counterfactual mid-training.} Pearson $r$ of the posterior on real videos and static images, with the kinematic branch trained on the same simulated clips without or with both counterfactual groups and the reweighting on the varied object. P101 stands for Physics 101 and IPE-R for IPE-Real.}
\label{tab:supp_ablation_cf}
\vspace{-0.6em}
\centering
\footnotesize
\setlength{\tabcolsep}{2.2pt}
\renewcommand{\arraystretch}{1.2}
\begin{tabular*}{\linewidth}{@{\extracolsep{\fill}}l cccccc}
\toprule
 & \multicolumn{3}{c}{Density $\rho$} & \multicolumn{2}{c}{Friction $\mu$} & Stiffness $E$ \\
\cmidrule(lr){2-4}\cmidrule(lr){5-6}\cmidrule(l){7-7}
Training & P101 & IPE-R & DL3DV & IPE-R & DL3DV & DL3DV \\
\midrule
Neither & 0.771 & 0.757 & 0.694 & 0.574 & 0.728 & 0.699 \\
Both, as in \method & \textbf{0.808} & \textbf{0.884} & \textbf{0.703} & \textbf{0.599} & \textbf{0.769} & \textbf{0.728} \\
\bottomrule
\end{tabular*}
\vspace{-1em}
\end{table}

\paragraph{Effect of Counterfactual Mid-Training.}
\label{sec:supp_ablation_cf}
This ablation tests whether the two parts of counterfactual mid-training that act on the varied object improve the posterior on real videos and static images. We train the kinematic branch in the same three stages of 4{,}000, 2{,}000 and 2{,}000 steps on the same simulated clips without these two parts, namely training in counterfactual groups and the reweighting of the loss on the varied object, and keep the redrawn labels outside the varied object and in camera-only groups. \cref{tab:supp_ablation_cf} shows that counterfactual mid-training gives the higher Pearson $r$ in all six columns, with the largest gain of 0.127 on IPE-Real collision. Within a counterfactual group, the clips share the scene, the camera and the first frame, so only the motion caused by the varied property tells them apart. As \cref{sec:likelihood} motivates, the counterfactual groups keep the kinematic branch from reading appearance, which the appearance branch already covers, and the reweighting makes its output proportional to the likelihood over the property range. Together they let the kinematic branch add motion evidence without counting appearance twice.

\paragraph{Precision Weighting in Bayesian Fusion.}
\label{sec:supp_weights}
This analysis tests whether weighting each factor by its precision matters or whether any combination of the two factors would do. We compare the product of Eq.~(\ref{eq:poe}) with two standard equal-weight combinations of predictive distributions, the linear opinion pool~\cite{stone1961,gneiting2013} and the average of the two means, by their continuous ranked probability score~\cite{gneiting2007} over the 14 dataset and property pairs. The mean score is 0.266 for the product, 0.314 for the linear opinion pool and 0.338 for the average of the two means, and the score of the product is significantly lower than that of both, with $p < 0.002$ against each in an exact two-sided Wilcoxon signed-rank test. In the product, each factor contributes to the posterior mean in proportion to its precision. In each latent cell and channel, the appearance prior mean receives the weight $\sigma_V^2 / (\sigma_A^2 + \sigma_V^2)$ and the kinematic likelihood mean the rest. For this analysis, we summarize this weight on each queried object or region by $w$, computed from $\sigma_A^2$ and $\sigma_V^2$ averaged over the latent cells of the object. Let $\Delta$ be the absolute error of the kinematic likelihood alone minus that of the appearance prior alone, so that $\Delta$ is positive where the appearance prior is the more accurate factor. On IPE-Sim, the Spearman correlation between $w$ and $\Delta$ is 0.29 for density, 0.36 for friction and 0.23 for stiffness, with 95\% bootstrap intervals from 0.14 to 0.42, 0.19 to 0.50 and 0.09 to 0.36, all above zero. The weight of the appearance prior thus tends to rise where it is the more accurate factor, while equal weights give each factor a fixed half share in every latent cell. The variance of the appearance prior comes from the ranges of the recognized material classes and that of the kinematic likelihood from its variance head, so Bayesian fusion adapts the fusion weight in each latent cell without adding trainable parameters.

\end{document}